\documentclass[preprint,12pt]{elsarticle}
\usepackage{amssymb}
\usepackage{amsmath}
\usepackage{soul}
\usepackage{graphicx}
\usepackage{textcomp}
\usepackage{xcolor}
\usepackage[normalem]{ulem}

\usepackage[T1]{fontenc}
\usepackage{comment}
\usepackage{algpseudocode}
\usepackage{algorithm}
\usepackage{tikz}
\usepackage{dsfont}
\usepackage[acronym]{glossaries}

\makeatletter
\let\MYcaption\@makecaption
\makeatother

\usepackage[compatibility=false]{caption}
\usepackage[font=footnotesize]{subcaption}

\usepackage{siunitx}
\usepackage{multirow}
\usepackage{booktabs}
\usepackage{tabularx}
\usepackage{array}
\usepackage{makecell}
\usepackage[flushleft]{threeparttable} 
\usepackage{balance}
\usepackage{url}
\usepackage{longtable}
\usepackage{tabularray}

\newcommand{\myarrow}[1][-45]{%
	\mathrel{
		\text{$
			\begin{tikzpicture}[baseline = -0.5ex]
			\node[inner sep=0pt,outer sep=0pt,rotate = #1] (a) at (0,0)  {$\xrightarrow{}$};
			\end{tikzpicture}
		$}
	}
}
\newcommand\bigO[1]{$\mathcal{O}(#1)$}
\newcommand{\real}{\ensuremath{\mathds{R}}}

\newacronym{ai}{AI}{artificial intelligence}
\newacronym{bci}{BCI}{Brain-Computer Interface}
\newacronym{bdtw}{BlockDTW}{Block-wise DTW}
\newacronym{cnn}{CNN}{Convolutional Neural Network} 
\newacronym{dl}{DL}{Deep Learning}
\newacronym{dtw}{DTW}{Dynamic Time Warping}
\newacronym{eeg}{EEG}{Electroencephalogram} 
\newacronym{mse}{MSE}{Mean Square Error} 
\newacronym{ml}{ML}{machine learning}
\newacronym{sdtw}{SoftDTW}{}
\newacronym{vae}{VAE}{variational autoencoder}
\newacronym{div}{DTW-div}{DTW divergence}
\newacronym{otw}{OTW}{Optimal Transport Warping}

\journal{Applied Soft Computing}

\begin{document}

\begin{frontmatter}

    \title{BlockDTW: Efficient, Parallel and Differentiable Time-Series Alignment for Neural Learning Systems}

    \author[label1]{Alberto Zancanaro}
    
    \author[label2]{Leonardo Badia} 
    
    \author[label3]{Giulia Cisotto} 

    \affiliation[label1]{organization={Luxembourg Centre for Systems Biomedicine},
                 addressline={6 Av. du Swing},
                 city={Esch-Belval Sanem},
                 postcode={4367},             
                 country={Luxembourg}}
    
    \affiliation[label2]{organization={Department of Information Engineering, University of Padova},
                 addressline={via Gradenigo 6/b},
                 city={Padova},
                 postcode={35121},
                 country={Italy}}

    \affiliation[label3]{organization={Dept. Mathematics, Informatics, and Geosciences, University of Trieste},
                 addressline={via Economo 12/3},
                 city={Trieste},
                 postcode={34123},
                 country={Italy}}             


    \begin{abstract}  
    Dynamic Time Warping (DTW) is a cornerstone technique for measuring similarity between time-series under temporal distortions, but its quadratic time and space complexity severely limits scalability, real-time deployment, and its use as a loss function in neural time-series learning systems. Several approximations have been proposed to address these limitations, often trading off accuracy, differentiability, or computational efficiency. In this work, we introduce BlockDTW, a block-wise, differentiable temporal-alignment loss that partitions time-series into non-overlapping segments and computes local alignments independently. The local alignment terms are aggregated into a global learning objective, preserving compatibility with gradient-based optimization while enabling efficient neural-network training. By constraining the admissible warping paths to block junctions (or \emph{islands}), BlockDTW reduces computational complexity from $\mathcal{O}(N^2)$ to $\mathcal{O}(bN)$, while its parallel implementation processes the independent blocks concurrently. We evaluate BlockDTW across three representative tasks: (i) similarity measurement and alignment of synthetic frequency-varying sinusoids, (ii) time-series prediction using feedforward neural networks on the Trace dataset and $73$ datasets from the UCR Archive, and (iii) training a deep neural model (hvEEGNet) for high-fidelity reconstruction of multichannel EEG signals. Experimental results show that BlockDTW provides a good approximation of SoftDTW, achieves prediction and reconstruction performance comparable to established differentiable alignment losses, and significantly reduces computational cost, with hardware-dependent speedups reaching up to $120\times$ in dedicated parallel-runtime benchmarks. These findings establish BlockDTW as an efficient and scalable differentiable learning objective for neural models operating on temporally distorted sequences, with particular potential for real-time and biomedical learning applications.
    \end{abstract}

    \begin{keyword}
    Differentiable loss \sep Neural networks \sep Time-series learning \sep Dynamic time warping \sep Temporal alignment \sep Parallel computing \sep EEG
    \end{keyword}
    
\end{frontmatter}

\section{Introduction}
\gls{dtw} has long been regarded as the gold standard for aligning time-series affected by temporal distortions, as it explicitly computes an optimal warping path between signals~\cite{Sakoe_1978_dtw_original,itakura1975minimum,berndt1994using}. Despite its robustness, the original formulation of DTW suffers from quadratic time and space complexity, making it impractical for long sequences, large datasets, and real-time or learning-based scenarios.
This limitation is particularly relevant in neural learning systems, where differentiable alignment measures may be evaluated repeatedly during backpropagation over large training sets. Their computational cost directly affects training time and feasible sequence length and, when alignment is also required online, the real-time feasibility of the resulting system.
These requirements arise across several application domains, including healthcare and wellbeing, for example in stress-management systems~\cite{giorgi2025beyond}; Industry 5.0 and Digital Twins~\cite{tao2018digital}; and autonomous vehicles, for trajectory and sensor-signal alignment~\cite{zheng2015trajectory}. In all these settings, temporal similarity measures must be computed efficiently during model training and/or online inference.

To mitigate these issues, numerous DTW variants and approximations have been proposed. FastDTW~\cite{wu2020fastdtw} and pruning-based approaches reduce computation by constraining the search space, but may miss optimal alignments under complex distortions. \gls{sdtw}~\cite{cuturi2017soft} introduces differentiability by replacing the hard minimum with a smooth approximation, enabling its use as a loss function in neural networks, but it retains quadratic complexity. More recent approaches such as \gls{otw}~\cite{latorre2023otw} aim at linear complexity and differentiability, yet often sacrifice interpretability or fine-grained temporal alignment.

In many real-world contexts, particularly biomedical ones such as EEG, ECG, or EMG, relevant events are expected to occur within limited temporal neighborhoods, while large-scale misalignments are either unlikely or undesirable (e.g., artefacts aligning with physiological events)~\cite{cisotto2024ten,scapin2022shapley}. This observation motivates a block-wise abstraction of the alignment problem, where strong assumptions on global warping are relaxed in favor of locally constrained, computationally efficient matching.

Building on this insight, we propose \gls{bdtw}, an approximation of \gls{bdtw} that divides time-series into non-overlapping segments and computes local \gls{sdtw} scores independently, summing them to obtain a global similarity measure. This formulation significantly reduces computational cost, enables parallel execution, and preserves differentiability, making it suitable as a differentiable training objective for neural models that predict, reconstruct, or otherwise learn temporally structured sequences.
In the conference paper~\cite{zancanaro2025blockdtw}, we first introduced \gls{bdtw} and presented preliminary results demonstrating its promising potential. The present article substantially extends that work by providing a more comprehensive description of the method, an expanded discussion of the state of the art, large-scale benchmarking on the UCR Archive, a parallel implementation of the algorithm, and an additional discussion of its limitations and applicability. In addition, we publicly released the code for \gls{bdtw} as a Python package on GitHub\footnote{\url{https://github.com/jesus-333/dtw_loss_functions}} and PyPI\footnote{\url{https://pypi.org/project/dtw-loss-functions/}}.

From a neural-learning perspective, the main contributions of this work are threefold. First, we formulate BlockDTW as a differentiable temporal-alignment objective that can replace quadratic-complexity SoftDTW losses in gradient-based learning. Second, we evaluate its effect on neural prediction and reconstruction across heterogeneous time-series, including $73$ UCR datasets and multichannel EEG recordings. Third, we provide sequential and parallel implementations and characterize the resulting accuracy-efficiency trade-off across different hardware platforms.

The remainder of the paper is organized as follows. Section 2 reviews the foundations of Dynamic Time Warping and the most relevant related approaches. Section 3 introduces the proposed \gls{bdtw} method and describes the experimental setup, three case studies, and implementation details. Section 4 presents the experimental results and discusses the performance across the considered case studies. Finally, Section 5 concludes the paper and outlines directions for future research.

\section{Dynamic Time Warping}

\subsection{Foundational Work}
Let us define $x[i]$ and $y[j]$ as two time-series with $N$ and $M$ samples, respectively, $i = 1, 2,\ldots, N$, and $j = 1, 2,\ldots, M$. The problem is to compute a measure of their similarity (or, their distance). A recent survey of the most commonly used distance measures is available in~\cite{paparrizos2024survey}.
Euclidean distance, for example, is fundamental to compute the mean square error (MSE) and its variants (root MSE, mean absolute error) between $x$ and $y$: these methods sum the (squared) difference between corresponding time points, giving an aggregated measure of their time-to-time similarity. Note that this assumes that the two time series have the same length (or, the last samples of the longer sequence are discarded).
\emph{Cross-correlation function}, on the other hand, quantifies the similarity between two time-series as the integral of their point-wise product, at any given shift in time of the second one w.r.t.~the first.
\emph{Cosine similarity} has also been employed to quantify adherence of one time-series to another. However, it suffers from limitations for time-series and is confined to specific domains (e.g., information retrieval~\cite{raganato2020evaluation}). 
All the above measures turned out to be very sensitive to small distortions or shifts of one time-series w.r.t.~the other.

Thus, in the 1970s the dynamic programming algorithm called \emph{\gls{dtw}} was introduced~\cite{Sakoe_1978_dtw_original}.
The idea of dynamically aligning two time-series was first conceptualized in 1975 in~\cite{itakura1975minimum}, then brought to its modern version by~\cite{Sakoe_1978_dtw_original}, and finally popularized by~\cite{berndt1994using} for time-series analysis.

The algorithm operates in three main steps:
(i) a cost matrix $\Delta$ is created, associating its rows and columns to the amplitude values of $x(i)$ and $y(j)$, respectively. (ii) Starting from $\Delta(0,0)$, the value of each element is computed as
        \begin{equation}
        \begin{split}
        \Delta(i,j) = \delta(x[i], y[j]) \hspace{2pt} + \min[\Delta(i-1,j-1), \\  + \hspace{2pt} \Delta(i,j-1), \Delta(i-1,j) ],
        \end{split}
        \end{equation}
        if $i,j \geq 1$, otherwise $\Delta(i,j) = \delta(x(i), y(j))$, where $\delta(\cdot)$ is a distance function.

(iii) The final \gls{dtw} score is the lower right corner $\Delta(N, M)$ of the cost matrix. A pseudocode for this procedure is reported in Algorithm ~\ref{alg:dtw_algorithm}.

\begin{algorithm}
	\caption[Full DTW Algorithm]{Full DTW Algorithm}
	\label{alg:dtw_algorithm}
	\begin{algorithmic}
		\State $x \in \real^N, y \in \real^M$ 
		\State $\Delta_{0,0} = 0, \Delta_{0,1} = 0, \Delta_{1,0} = 0$ 
        \State $\Delta_{i, 0} = \infty, \Delta_{0, j} = \infty$ for $i,j \geq 2$
		\For{($i = 1$; $i \leq N$; $i = i + 1$)}
			\For{($j = 1$; $j \leq M$; $j = j + 1$)}
                \State $\Delta_{\min} = \min(\Delta_{i - 1, j}, \Delta_{i - 1, j - 1}, \Delta_{i, j - 1})$
				\State $\Delta_{i, j} = \delta(x_i, y_j) + \Delta_{\min}$
			\EndFor
		\EndFor

		\State \textrm{Return } $\Delta_{N, M}$
	\end{algorithmic}
\end{algorithm}

Formally, \gls{dtw} is computed as follows:
\begin{equation}
	\textrm{DTW}(x, y) =\min_{A \in \mathcal{A}_{n, m}} (\langle A, \Delta(x, y) \rangle)
	\label{eq:dtw}
\end{equation}
with $\Delta(x,y)$ as the distance matrix defined in Algorithm~\ref{alg:dtw_algorithm}, $\mathcal{A}_{n, m} \subset \{0, 1\}^{N \times M}$ as the set of binary alignment matrices~\cite{cuturi2017soft}, 
i.e., the matrices that contain a path from the upper left corner to the lower right corner, and $\langle \cdot , \cdot \rangle$ as the inner product. To create a path, $\rightarrow, \downarrow, \myarrow$ steps are allowed, only. The overall DTW \emph{score} between time-series $x$ and $y$ is given by the output of Algorithm~\ref{alg:dtw_algorithm}.

This algorithm has been applied in many different domains and has provided significant advantages compared to other measures of similarity, especially for its robustness to warping, distortion, and shift, enabling data analytics solutions to work with real-world time-series~\cite{serantoni2024integrating}.
Unfortunately, in its original formulation (called hereafter \emph{Full DTW}), \gls{dtw} has both time and space complexity of \bigO{NM}.
Since $N {\approx} M$, as a matter of fact, \gls{dtw} scales as \bigO{N^2} in time and memory.
it is worth noting that if the warping path is of no interest, then complexity reduces to \bigO{N}.

Since its first publication, many different versions have been proposed to address computational efficiency, without excessively sacrificing other important requirements such as accuracy, scalability, differentiability, non-negativity, and real-time constraints for applications like \gls{bci}~\cite{mohamed2023improving}.

\subsection{State of the art in DTW computation}
A number of algorithms have been proposed so far to improve the computational complexity of the original \gls{dtw}. Here, we summarize those that most closely align with our purposes.

FastDTW~\cite{salvador2007toward} is a linear-time and space approximation of \gls{dtw}, designed to scale by recursively computing \gls{dtw} on downsampled series and refining the path within a constrained window.        
It achieves very good \gls{dtw} approximation with runtime reductions of several orders of magnitude (complexity O(N)), but may miss optimal paths in highly non-linear alignments. Despite widespread use, recent works~\cite{wu2020fastdtw} question its real efficiency.

PruneDTW~\cite{PruneDTW2016} accelerates the exact computation of \gls{dtw} by exploiting Keogh’s lower bound~\cite{keogh2005exact} to prune unlikely cells from the cost matrix, i.e., it uses this bound to reduce the number of admissible alignment paths and thereby decreases the overall computational cost. Moreover, the method can be combined with a global constraint in the form of a restriction band, an a priori narrowing of the feasible path search region. Well-known examples of such bands are the Sakoe–Chiba band~\cite{Sakoe_1978_dtw_original} and the Itakura parallelogram~\cite{itakura1975minimum}. On UCR datasets, it achieved very good \gls{dtw} approximation with up to 20× speedups, though its performance drops when sequences are highly distorted.

Stochastic \gls{dtw}~\cite{CheverryGM2015} offers a probabilistic ensemble of alignment paths, enabling uncertainty modeling (e.g., for seismic data). While robust to noise, its reliance on sampling increases computational cost, limiting real-time and deep learning integration.

\gls{otw}~\cite{latorre2023otw} is a time-series similarity measure that frames alignment as a problem in the Optimal Transport (OT) domain. It treats each time series as a distribution of “mass” and computes a transport cost to map one to the other. \gls{otw} is designed to be linear in time/space complexity, differentiable, and parallelizable on modern hardware, making it suitable for integration into machine learning pipelines where traditional \gls{dtw} becomes a computational bottleneck. \gls{otw} also exhibits moderate sensitivity to temporal and shape distortions, which helps it capture meaningful differences between time series without incurring the high cost of exact alignment matrices. Despite these advantages, \gls{otw} has several limitations: the method’s emphasis on moderate sensitivity can limit its flexibility in scenarios where finer or stronger temporal elastic alignment is desired, potentially reducing alignment fidelity for highly non-linear time distortions; \gls{otw} produces a coupling (transport plan) rather than an explicit, interpretable alignment path, which may complicate analyses that require discrete warp paths as outputs (as for clinical applications); implementation involves algorithmic choices, regularization, and numeric settings that affect performance and stability, requiring careful tuning in real applications and potentially introducing trade-offs between accuracy and computational cost.

\gls{sdtw}~\cite{cuturi2017soft} is the most common differentiable \gls{dtw} approximation, reformulating \gls{dtw} as a smooth loss by replacing the minimum in \eqref{eq:dtw} with a soft-min operator.

Given a series of $n$ numbers, $[a_1, ..., a_n]$, the \emph{soft} minimum operation is defined as
\begin{equation}
	\textrm{min}^\gamma(a_1, ... , a_n) = -\gamma \log \sum_{i = 1}^{n}e^{-a_i / \gamma}
	\label{eq:soft_min}
\end{equation}
with $\gamma > 0$ being a smoothing hyperparameter. The lower $\gamma$ is, the closer \eqref{eq:soft_min} is to the minimum.
Then, \gls{sdtw} is defined as
\begin{align}
	\textrm{SDTW}_\gamma(x, y) & = \textrm{min}^\gamma (\langle A, \Delta(x, y) \rangle, A \in \mathcal{A}_{n, m}) \\
						& = -\gamma \log \sum_{A \in \mathcal{A}_{n, m}} e^{\langle A, \Delta(x, y) \rangle / \gamma} 
	\label{eq:sdtw}
\end{align}
With \gls{sdtw}, each sample of a time-series is compared with every sample of the other.
This means that the memory usage and the number of computations scale as \bigO{N^2}.

\gls{div} is simply derived from any measure of \gls{dtw} by the following formula:
\begin{equation}
	\label{eq:sdtw_divergence}
	D_\gamma(x, y) = \textrm{DTW}_\gamma(x, y) - \frac{1}{2} (\textrm{DTW}_\gamma(x, x) + \textrm{DTW}_\gamma(y, y))
\end{equation}
\gls{div} ensures non-negativity and minimization when the two time-series are very similar, at the cost of a higher computation time than a single \gls{dtw} computation. Specifically,  \gls{div} is affected by a factor $3$, as \gls{dtw} needs to be computed three times (this could be overcome by parallel computation). 

\begin{table}[htbp!]
    \caption{State of the art and \gls{bdtw}.}
    \centering
     \begin{threeparttable}[b]
    \small
\setlength{\tabcolsep}{4pt}
\renewcommand{\arraystretch}{1.25}

\begin{tabular}{
    |>{\raggedright\arraybackslash}m{3.0cm}
    |>{\centering\arraybackslash}m{1.7cm}
    |>{\centering\arraybackslash}m{1.7cm}
    |>{\centering\arraybackslash}m{1.8cm}
    |>{\centering\arraybackslash}m{4.0cm}|
}
        \hline
        \centering\textbf{Method} & \textbf{Time} & \textbf{Space} & \textbf{Approx.} & \parbox[c][1.5cm][c]{4cm}{
    \centering\bfseries Usable as neural \\ network    loss} \\
        \hline
        Full DTW~\cite{Sakoe_1978_dtw_original} & \bigO{N^2} & \bigO{N^2} & Baseline & No \\
    
        FastDTW~\cite{salvador2007toward} & \bigO{N} & \bigO{N} & Very good & No \\
        
        PruneDTW~\cite{PruneDTW2016} & \bigO{kN}& \bigO{N^2} & Very good & * \\
        
        
        Stochastic DTW~\cite{nakagawa1988speaker} & \bigO{kN^2} & \bigO{kN^2} & Good & No \\ 
        
        SoftDTW~\cite{cuturi2017soft} & \bigO{N^2} & \bigO{N^2} & Good & Yes \\ 
        
        SmoothDTW~\cite{mensch2018differentiable} & \bigO{N^2} & \bigO{N^2} & Good & *** \\
        
        DecDTW~\cite{xu2023decdtw} & \bigO{N^2} & \bigO{N^2} & Very good & *** \\
        
        OTW~\cite{latorre2023otw} & \bigO{N} & \bigO{N} & Good & Yes \\
        
        TimePoint~\cite{weber2025timepoint} & \bigO{LL'}$^{\dag}$ & \bigO{LL'} & Good & No \\
        
        \emph{BlockDTW} & $\mathcal{O}(bN)^{\dag\dag}$ & \bigO{bN} & Good & Yes\\
        \hline
    \end{tabular}
    \begin{tablenotes}[flushleft]
         \footnotesize
         \item $^*$only if \emph{min} is replaced with \emph{softmin}; $^{**}$model-dependent; $^{***}$implicit differentiation (computationally heavier than native differentiation); $^{\dag}$ $L\ll N$ and $L' \ll M$, where $L$ and $L'$ are the numbers of keypoints in the two time-series number of keypoints in the two time-series; $^{\dag\dag}$\bigO{b^2} in case of parallel implementation.
    \end{tablenotes}
    \end{threeparttable}
    \label{tab:sota}
\end{table}

In~\cite{latorre2023otw}, the authors proposed the \gls{otw} algorithm which showed linear time and space complexity and differentiability. Also, the authors claimed that the algorithm was parallelized. However, performance was tested on datasets different from those used in this work (a simpler synthetic dataset including triangle or square signals with some amount of time shift, plus white noise) and different tasks (specifically, classification via deep learning and 1-nearest neighbor clustering, and hierarchical clustering), making it difficult to fairly compare the two works.

A very recent article introduced \emph{TimePoint}~\cite{weber2025timepoint}, an algorithm whose alignment strategy relies on discrete rules (keypoint extraction and matching). While promising, this method does not allow differentiation or backpropagation.
Table~\ref{tab:sota} reports a list of the most relevant and recent algorithms for DTW computation. They are compared based on their time and space complexity, approximation quality w.r.t.~the Full DTW (assuming DTW gives the best distance path between the time-series, i.e., distance measurement accuracy), and differentiability. We included other methods, not discussed here due to space constraints.

\begin{figure*}
    \begin{subfigure}[b]{0.32\textwidth}
        \includegraphics[width=\linewidth]{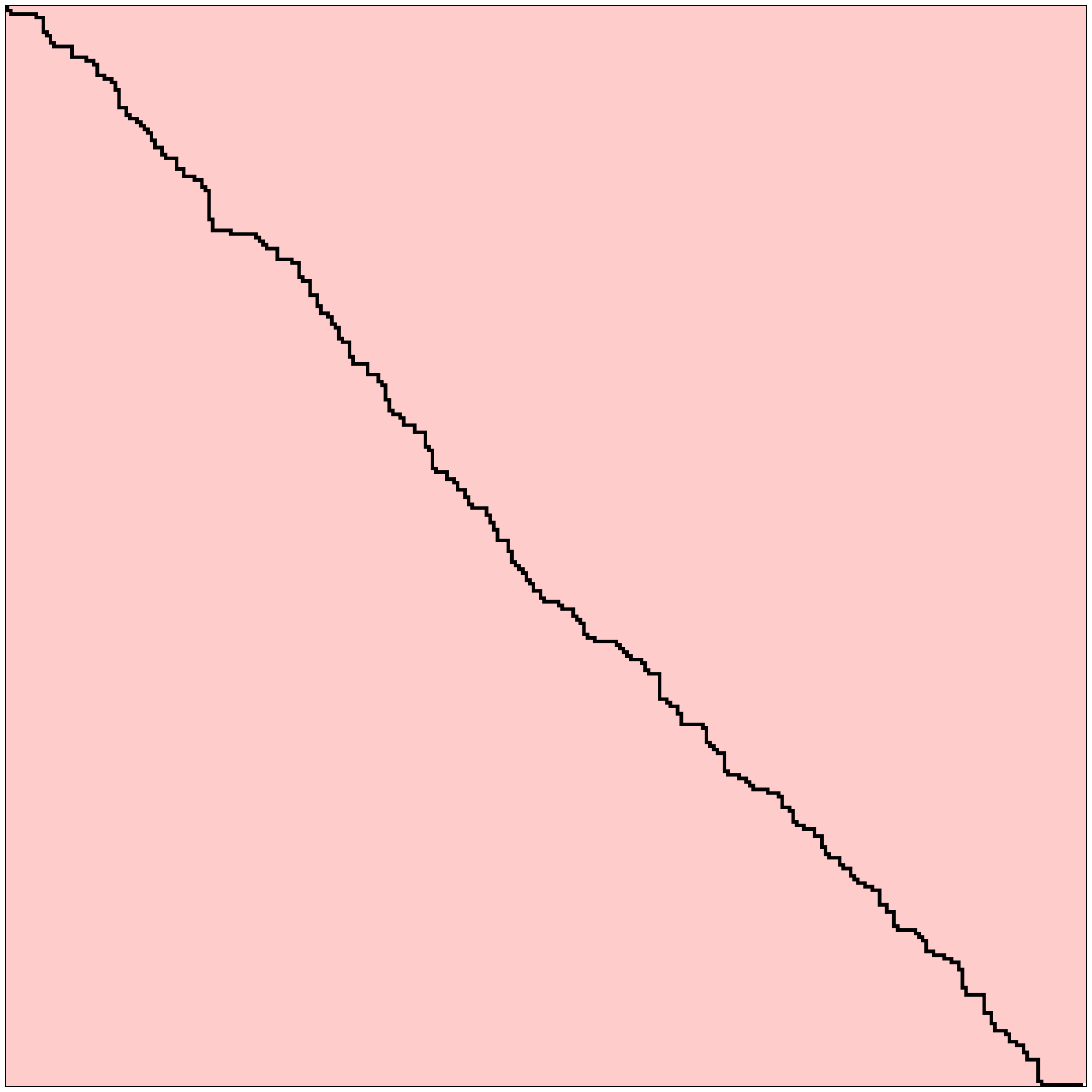}
        \caption{\gls{sdtw}}
    \end{subfigure}
    \begin{subfigure}[b]{0.32\textwidth}
        \label{subfig:pruned_DTW}
        \includegraphics[width=\linewidth]{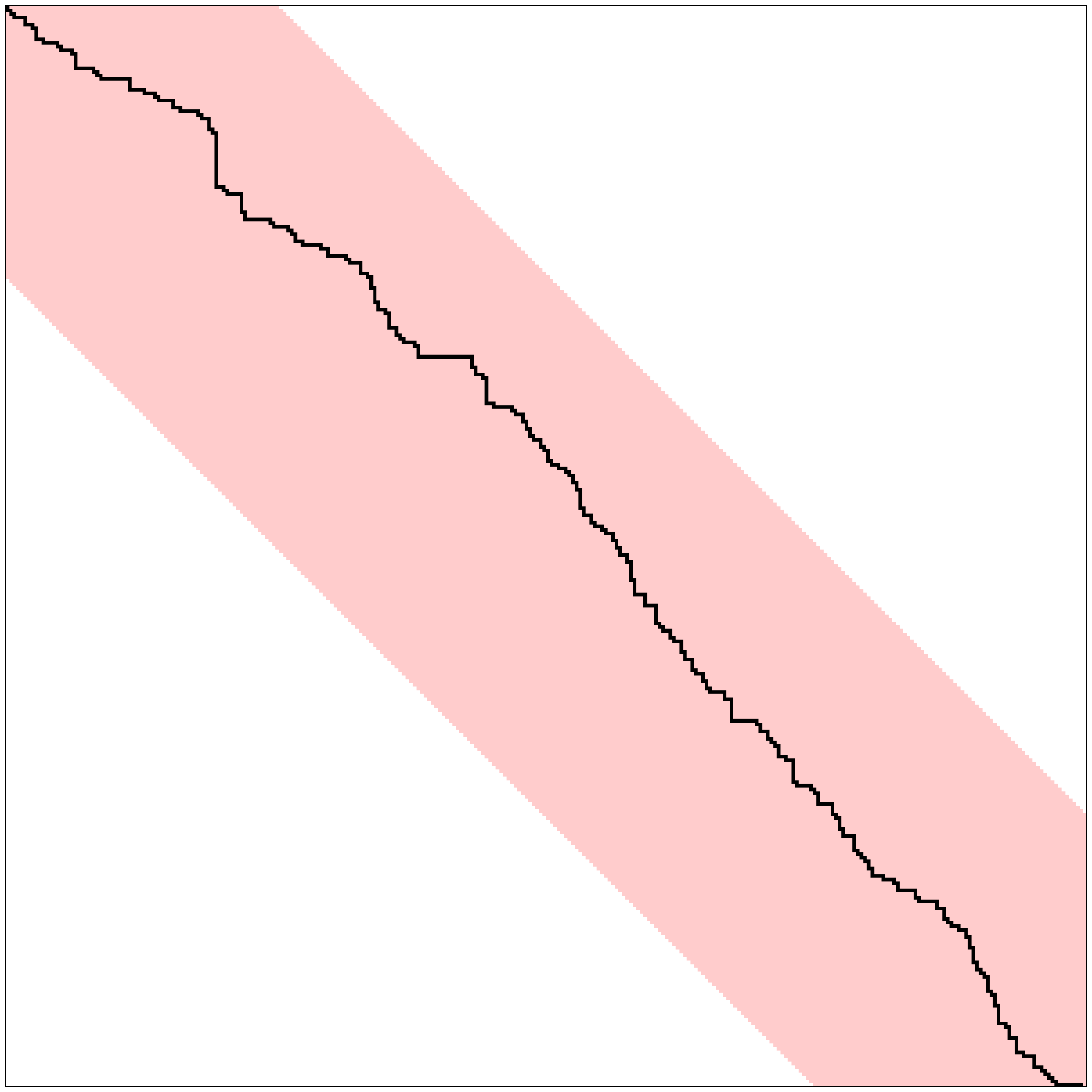}
        \caption{PruneDTW}
    \end{subfigure}
    \begin{subfigure}[b]{0.32\textwidth}
        \includegraphics[width=\linewidth]{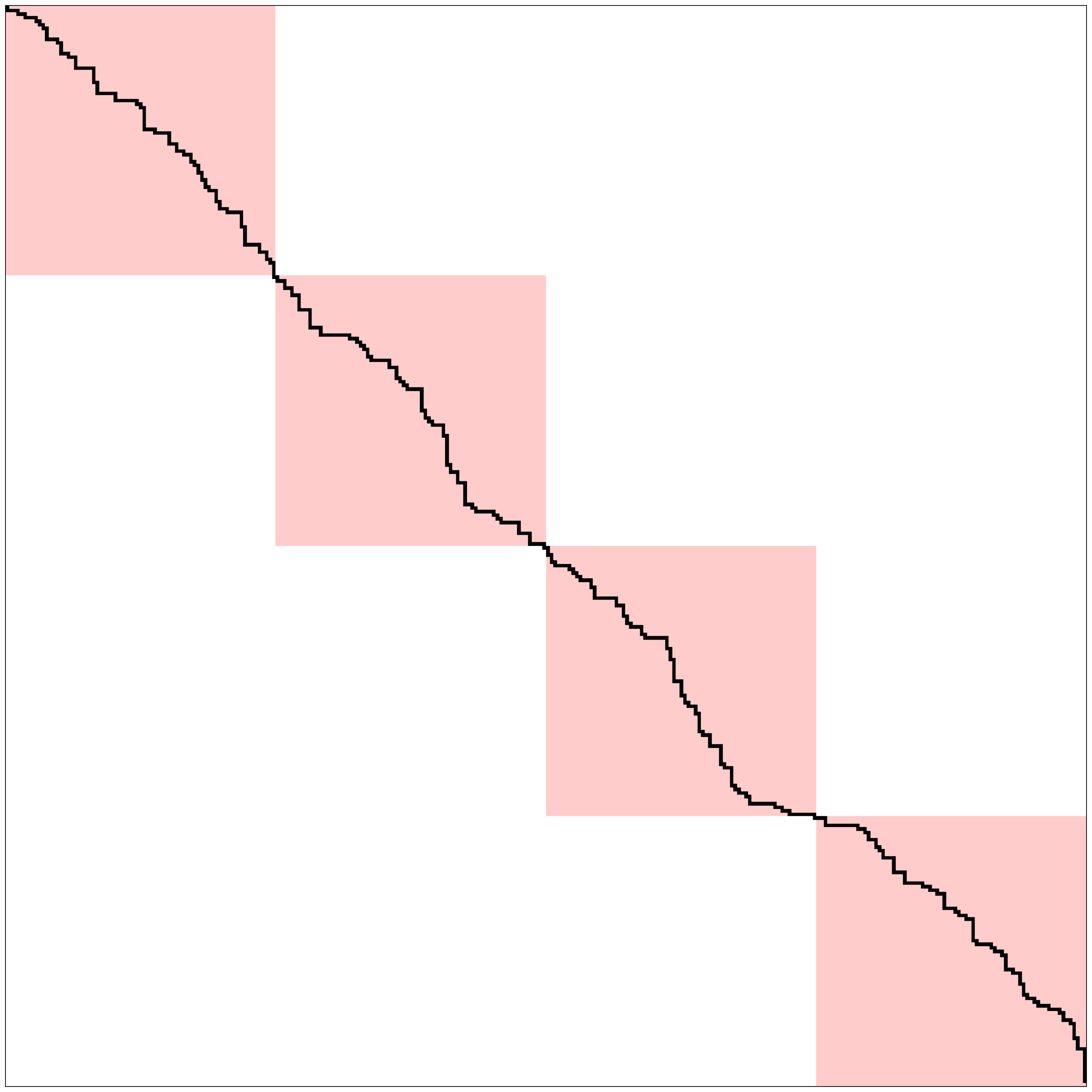}
        \caption{Block-DTW}
    \end{subfigure}

	\caption[BlockDTW]{Example of hypothetical DTW path and computation constraints for (left) \gls{sdtw}, (center) PruneDTW with Sakoe-Chiba band and (right) \gls{bdtw}. In line with~\cite{salvador2007toward}, a constraint represents an abstraction strategy (i.e., a way to decrease resolution in favor of a lightweight computation).}
	\label{fig:block_sdtw}
\end{figure*}

In line with~\cite{salvador2007toward}, we adopt an \emph{abstraction} strategy, where \gls{dtw} is computed on a reduced representation of the data. We call this solution \emph{\gls{bdtw}}, and we show how it is computationally efficient (\bigO{bN}), accurate, differentiable, scalable, and feasible for real-time scenarios such as \gls{bci}.
A depiction of our \emph{abstraction} strategy is shown in Fig.~\ref{fig:block_sdtw}.

Among the considered methods, only differentiable formulations can be directly used as learning objectives in end-to-end neural models. SoftDTW retains the alignment properties of DTW and supports gradient-based optimization, but its quadratic complexity may dominate the cost of training. BlockDTW specifically addresses this learning-system bottleneck by preserving differentiability while decomposing the alignment objective into computationally independent local terms.

\section{Methods} \label{sec:methods}

\subsection{BlockDTW} \label{subsec:block_SDTW}

To reduce the memory and computational costs of obtaining \gls{dtw}, we propose to divide the two signals into non-overlapping blocks and compute \gls{sdtw} (or \gls{sdtw} divergence) between corresponding blocks, i.e., the first block of a signal with the first block of the other. This is repeated for the second block and the following ones as well.
Formally, if we consider two time-series of the same length $N$ and choose block size $b$, then each time-series is divided into $\frac{N}{b}$ blocks. Then, a DTW measure is obtained from each block (via  \gls{sdtw}), providing $N/b$ independent measures, which are summed.
Given $N/b$ \gls{sdtw} computations on pairs of segments of length $b$ (i.e., each one with complexity of \bigO{b^2}), the overall complexity results in \bigO{bN}. Furthermore, computations for each block are independent of those for the other blocks. Thus, a parallel implementation can be exploited, reducing time complexity to \bigO{b^2}. Note that $b < N $ and therefore $ b^2 < bN$.

The pseudocode to implement \gls{bdtw} is shown in Algorithm~\ref{alg:sdtw_block_algorithm}.
Note that if $\textrm{mod}(N, b) = 0$ (i.e., $b$ divides $N$ without remainder) then the \textit{else} branch in the algorithm is unnecessary.
\begin{algorithm}[htbp!]
	\caption[SDTW-Block algorithm]{\gls{bdtw} Algorithm}
	\label{alg:sdtw_block_algorithm}
	\begin{algorithmic}
		\State $x \in \real^N, y \in \real^N$ 
		\State $\Delta_B = 0$                                        
		\For{($k = 0$; $k \leq  \lfloor N /b \rfloor $; $k = k + 1$)}
			\If{$k  \leq \lfloor N /b \rfloor - 1$} 
				\State $I_k = [kb, kb{+}1,\!...,(k{+}1)b - 1]$           
			\Else                                                    
				\State $I_k = [kb, kb + 1, ... ,N]$                 
			\EndIf 
			\State $x_k = x[I_k]$                               
			\State $y_k = y[I_k]$                               
			\State $\Delta_B = \Delta_B + \textrm{\gls{sdtw}}(x_k, y_k)$
		\EndFor

		\State \textrm{Return } $\Delta_B$
	\end{algorithmic}
\end{algorithm}

The main output from the model is $\Delta_B$, that is the distance value between time-series $x$ and $y$, as measured by \gls{bdtw}.
A formal definition of the final \emph{score} $\Delta_B$ is given by
\begin{equation}
	\label{eqn:sdtw_block_equation}
	\Delta_B = \sum_{k = 1}^{k = \lceil N /b \rceil} \textrm{\gls{sdtw}} (x_{I_k}, y_{I_k})
\end{equation}
with $I_k$ being the indices of the $k$-th block, and $x_{I_k}, y_{I_k}$ the sample of the two time-series to compare for block $k$.

Since \gls{bdtw} is defined as the sum of independent \gls{sdtw} terms, its gradient with respect to the predicted sequence is the sum of the corresponding block-level gradients. Therefore, the proposed loss can be directly optimized through standard backpropagation. Gradient propagation is local to each block, however, and dependencies spanning multiple block boundaries may not be fully represented. This constitutes the main learning-related trade-off controlled by the block-size parameter.

\subsection{Case studies}
The three case studies are designed to evaluate complementary properties of BlockDTW: its alignment behavior under controlled temporal distortions, its suitability as a loss for neural time-series prediction across heterogeneous datasets, and its integration into a deep variational architecture for multichannel signal reconstruction.

\subsection*{Case Study 1: Time-series alignment and distance}
\begin{figure*}[htbp!]
    \centering
    \includegraphics[width=\textwidth]{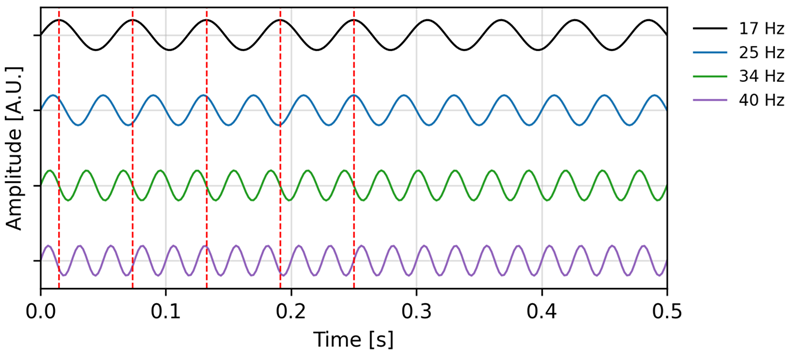}
    \caption{Case study 1 (variable-frequency sinusoids). Sinusoids at the fundamental frequency $f_1=17$~Hz, $f_2=25$~Hz, $f_2=34$~Hz, and $f_2=40$~Hz, respectively. The figure shows the degree of temporal mismatch the four time-series have.}
    \label{fig:sinusoids}
\end{figure*}

We generated a sinusoidal time-series with fundamental frequency $f_1$ and amplitude $A_1$, and computed its \emph{similarity} w.r.t.\ a second sinusoid with amplitude $A_2$ but variable frequency ($f_2$).
We computed the similarity using \gls{sdtw}, PruneDTW and our \gls{bdtw}.
The aim is to verify to what extent \gls{bdtw} provides results that differ from \gls{sdtw}.
Fig.~\ref{fig:sinusoids} shows an example of sinusoids generated in this case study. Even though they all have zero phase, their temporal mismatch (i.e., the temporal distance between peaks in one time-series and the other) is varying over time.

\subsection*{Case Study 2: Time-series prediction}
We trained a feedforward neural network (FFNN) to predict the last $100$ samples of numerous time-series taken from different public datasets.
The FFNN consists of two hidden layers, each with $256$ neurons. The hidden layers use a SELU activation function and batch normalization. No activation is applied to the output. In the training, stochastic gradient descent was employed with a learning rate of $0.001$ and we set the training duration to $60$ epochs. No learning rate scheduler was used.

To evaluate our \gls{bdtw} and compare it w.r.t.~other loss functions, we trained a separate FFNN model (with the same architecture and training strategy) for each distance measure. As differentiability was required, \gls{sdtw}, \gls{sdtw}-divergence, PruneDTW, and \gls{otw} were included in the comparison (see Table~\ref{tab:sota}). For \gls{sdtw} and \gls{bdtw}, we set $\gamma = 1$ (default value). For \gls{bdtw}, we tested block sizes of $b = 10$, $b = 50$, and $b = 100$.

To fairly evaluate the prediction quality across different distance measures, we decided to exploit the original \gls{dtw} to quantify the distance between the prediction and the groundtruth.

Unfortunately, in our specific setting, where we aim to compare the quality of our predictions across multiple datasets, a direct application of \gls{dtw} is not feasible. This limitation arises because the final numerical value of \gls{dtw} depends on the length of the input signals, which makes it unsuitable for comparing results obtained from datasets with differing signal durations.

Thus, to enable a consistent and meaningful comparison across datasets, we introduce a prediction quality metric called the \emph{prediction efficiency score} $E$. $E$ is defined as the ratio between $m$, the length of the prediction (which in our case is $100$), and $L_{DTW}$, the length of the DTW path obtained by comparing, through \gls{dtw}, the output of our neural network with the ground-truth signal. Mathematically:

\begin{equation}
    \label{eq:R_metric}
    E = \frac{m}{L_{DTW}},
\end{equation}

When the prediction is perfect, the \gls{dtw} path aligns with the main diagonal of the \gls{dtw} cost matrix: thus, $L_{DTW}$ is equal to $m$ and $E$ takes the value of $1$.
Conversely, in the worst-case scenario, the \gls{dtw} algorithm proceeds along the longest possible path, i.e., the one that first moves vertically down to the bottom of the matrix and then horizontally to the right bottom corner. In this case, $L_{DTW}$ is equal to $(2m - 1) \simeq 2m$ and $E$ takes the value of $\simeq 0.5$.
It is worth noting that the quantity $E$ can only take on $m$ distinct values, which are uniformly distributed over the interval $[0.5, 1]$, as the numerator takes the value of $m$, whereas the denominator can only assume discrete integer values in the range from $m$ to $2m - 1$.

\subsection*{Case Study 3: Neural Network training}\label{subsec:hvEEGNet}
We evaluated \gls{bdtw} as the loss function to train \emph{hvEEGNet}, a hierarchical variational autoencoder designed by the authors to reconstruct multi-channel EEG time-series with high fidelity~\cite{cisotto2024hveegnet}. 
We used the popular public EEG dataset called \emph{\gls{bci} competition IV dataset 2a}~\cite{dataset_2a_BCI_competition} and compared the quality of the reconstruction with the one obtained using \gls{sdtw}.
Time-series were sampled with a sampling frequency of $\SI{250}{\hertz}$, were segmented into $1000$-samples-long segments, corresponding to about $4$~s, and were simultaneously acquired from $22$ different channels (spatial locations).

\subsection{Implementation}
\label{subsec:implem}
We fully implemented \gls{bdtw} in Python and made it available on GitHub\footnote{\url{https://github.com/jesus-333/dtw_loss_functions}} and through a Python package, available on PyPI under the name \textit{dtw loss functions}\footnote{\url{https://pypi.org/project/dtw-loss-functions/}}. All experiments for case study~$2$ were conducted on an NVIDIA Tesla V100 SXM2 GPU with $16$\,GB of VRAM, provided via the IRIS node of the ULHPC~\cite{Varrette_2022_ulhpc}, the high-performance computing infrastructure of the University of Luxembourg. For case study~$3$, we employed the free cloud service Google Colab, utilizing an NVIDIA Tesla T4 GPU with $12.7$\,GB of RAM and $15$\,GB of VRAM. Finally, to estimate the computational resource savings, we also compared the two aforementioned hardware configurations with a MacBook Pro equipped with an M4 Pro processor and $24$~GB of RAM.
Our implementation of \gls{bdtw} leverages the existing \gls{sdtw} implementation to perform the computation within each individual block.
Based on some preliminary empirical tests, we adopted the implementation of the open-source version by~\cite{maghoumi2020dissertation_softDTWCUDA_1,maghoumi2021deepnag_softDTWCUDA_2}, available on GitHub.
Unfortunately, this implementation is limited to input sequences of up to $1024$ samples due to CUDA constraints. This constraint might appear to be a relevant limitation for the applicability of our \gls{bdtw}: however, the algorithm overcomes this issue by processing longer signals in segmented blocks of up to $1024$ samples.
The maximum length of $1024$ does not represent a serious limitation in many real-world contexts. For example, in biomedical applications where biosignals are acquired, \gls{bdtw} provides an ideal trade-off between computational efficiency and appropriate signal length. Signals such as EEG, ECG, or EMG are typically sampled at \SI{250}{\hertz}, \SI{500}{\hertz}, or \SI{1000}{\hertz} and the typical segment duration ranges from $0.125$ to $2$~\SI{}{\second}~\cite{yuvaraj2024optimal, zancanaro2024impact}.
Therefore, $1024$ samples correspond to a signal duration of about $1$-$4$~s, which is sufficient for most common applications.
Moreover, it is worth noting that longer signals may become non‑stationary or convey redundant content when the lowest frequencies of interest are around 0.5–1~Hz; therefore, segmentation into shorter segments is highly recommended.


\section{Results and discussion} \label{sec:results}

We show the performance of \gls{bdtw} in the three case studies described in Section~\ref{sec:methods}.

\subsection{Case Study 1: Time-series alignment and distance}
\begin{figure}
\centering
    \begin{subfigure}[b]{0.49\textwidth}
        \includegraphics[width=\textwidth]{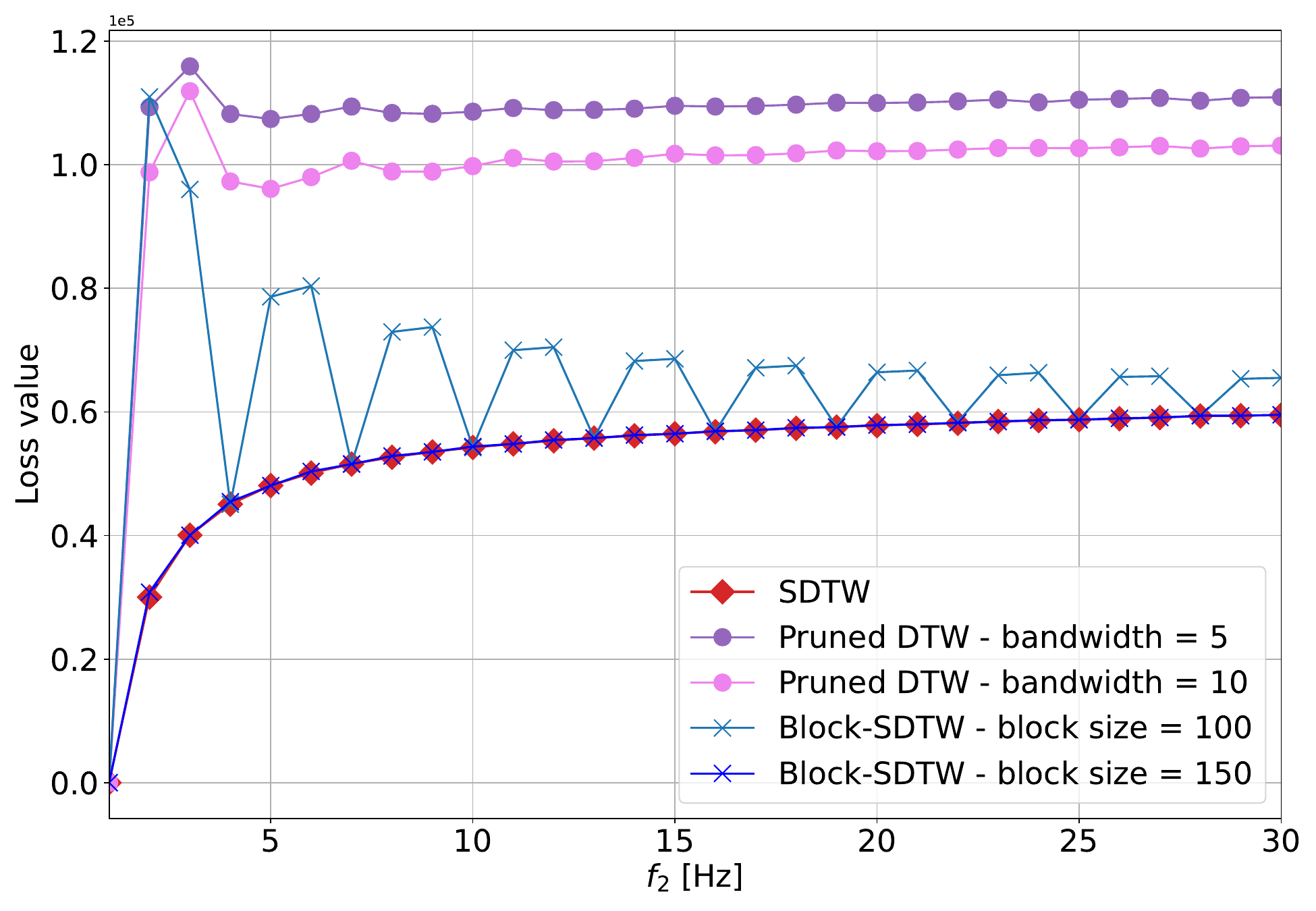}
        \caption{Fundamental Frequency \SI{1}{\hertz}.}
    \end{subfigure}
    \begin{subfigure}[b]{0.49\textwidth}
        \includegraphics[width=\textwidth]{fig3_sine1Hz_NEW.pdf}
        \caption{Fundamental Frequency \SI{17}{\hertz}.}
    \end{subfigure}
    \caption{Case study 1 (variable-frequency sinusoids). Comparison between similarity measurements provided by \gls{sdtw}, PruneDTW (with bandwidth set to $5$ and $10$), and \gls{bdtw} (with $b = 100, 150$). (a) Fundamental frequency at $1$~Hz. (b) Fundamental frequency at $17$~Hz.}	\label{fig:sine}
\end{figure}

Two sinusoidal time-series with fundamental frequencies of $f_1 = 1$~Hz and $f_1 = 17$~Hz, both with amplitude $A_1 = 1$, were generated for two different tests. For each one, we computed its \emph{similarity} with another sinusoid with amplitude $A_2 = 1$ and variable frequency $f_2$ ranging from $1$~Hz to $30$~Hz or from $17$~Hz to $46$~Hz, respectively. Similarity was measured using \gls{bdtw} with $b = 100$ and $150$. Then, results were compared w.r.t.~\gls{sdtw} and PruneDTW with two different levels of pruning, namely \emph{bandwidth values} of $5$ and $10$.
Fig.~\ref{fig:sine} presents the two examples with the fundamental frequency set to $1$~Hz and $17$~Hz, respectively.

We can observe that when the two sinusoids are the same ($f_2 = f_1$), then all computations of DTW return a zero value. As soon as the frequency difference between the two sinusoids increases, \gls{sdtw} increases smoothly, while \gls{bdtw} approximates \gls{sdtw} depending on the value of $b$.
More specifically, the smaller $b$ is, the more sensitive \gls{bdtw} is to local variations between the two sinusoids, and the higher the value it may eventually return compared to \gls{sdtw}. In some particular cases, \gls{bdtw} approaches \gls{sdtw} with a periodicity that depends on the relationship between the sampling frequency, the block size, and the frequency of the sinusoid.
The systematic analysis of the behavior observed in Fig.~\ref{fig:sine} deserves deeper analysis, which is left for future work.
Finally, PruneDTW provides a very poor approximation when the fundamental frequency is at $1$~Hz (see Fig.~\ref{fig:sine}(a)), no matter what value $f_2$ takes. It shows much better performance for the bandwidth value set to $10$ in the case when the fundamental frequency is at $17$~Hz (see Fig.~\ref{fig:sine}(b)) and $f_2$ increases.

\subsection{Case Study 2: Time-series prediction}
All time-series in the \textit{Trace} dataset of the \emph{tslearn} library~\cite{tslearn_dataset_trace} and the datasets in the \emph{UCR Archive}~\cite{dau2019ucr} were used for testing the prediction performance of \gls{bdtw}. As the prediction length was set to $100$ samples for all time-series, we excluded those time-series shorter than $200$ samples. According to this criterion, we trained our model on $87$ out of the original $130$ datasets from the \emph{UCR Archive}. Details on each of them can be found in Table~\ref{tab:details_casestudy2_1} and Table~\ref{tab:details_casestudy2_2}.
Furthermore, $73$ out of $87$ finally survived, as for some of them training failed due to gradient explosion or vanishing phenomena, irrespectively of the specific loss function.

\begin{figure*}[htpb!]
    \begin{subfigure}[b]{0.49\textwidth}
        \includegraphics[width=\linewidth]{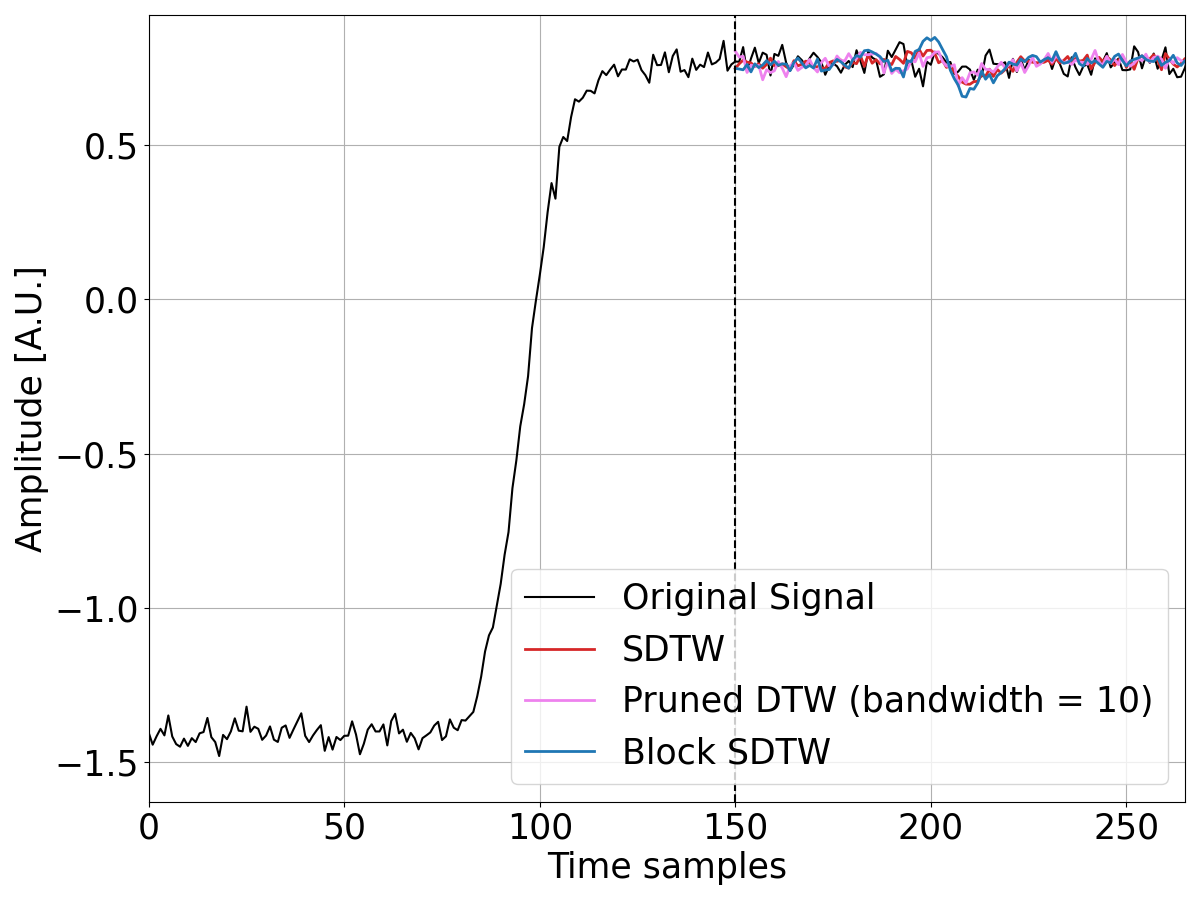}
        \caption{Trace Dataset.}
    \end{subfigure}
    \begin{subfigure}[b]{0.49\textwidth}
        \includegraphics[width=\linewidth]{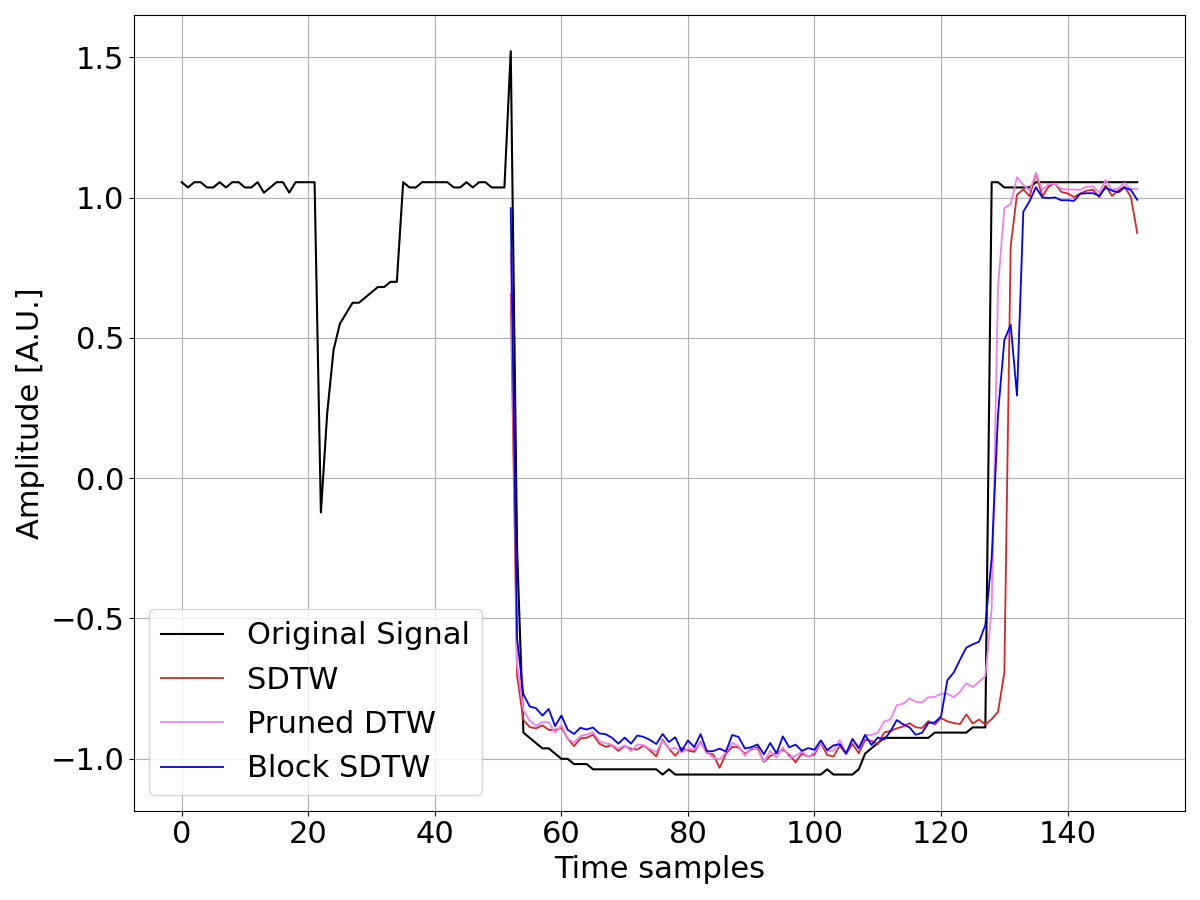}
        \caption{UCR Archive - \emph{Wafer}}
    \end{subfigure}

    \begin{subfigure}[b]{0.49\textwidth}
        \includegraphics[width = \linewidth]{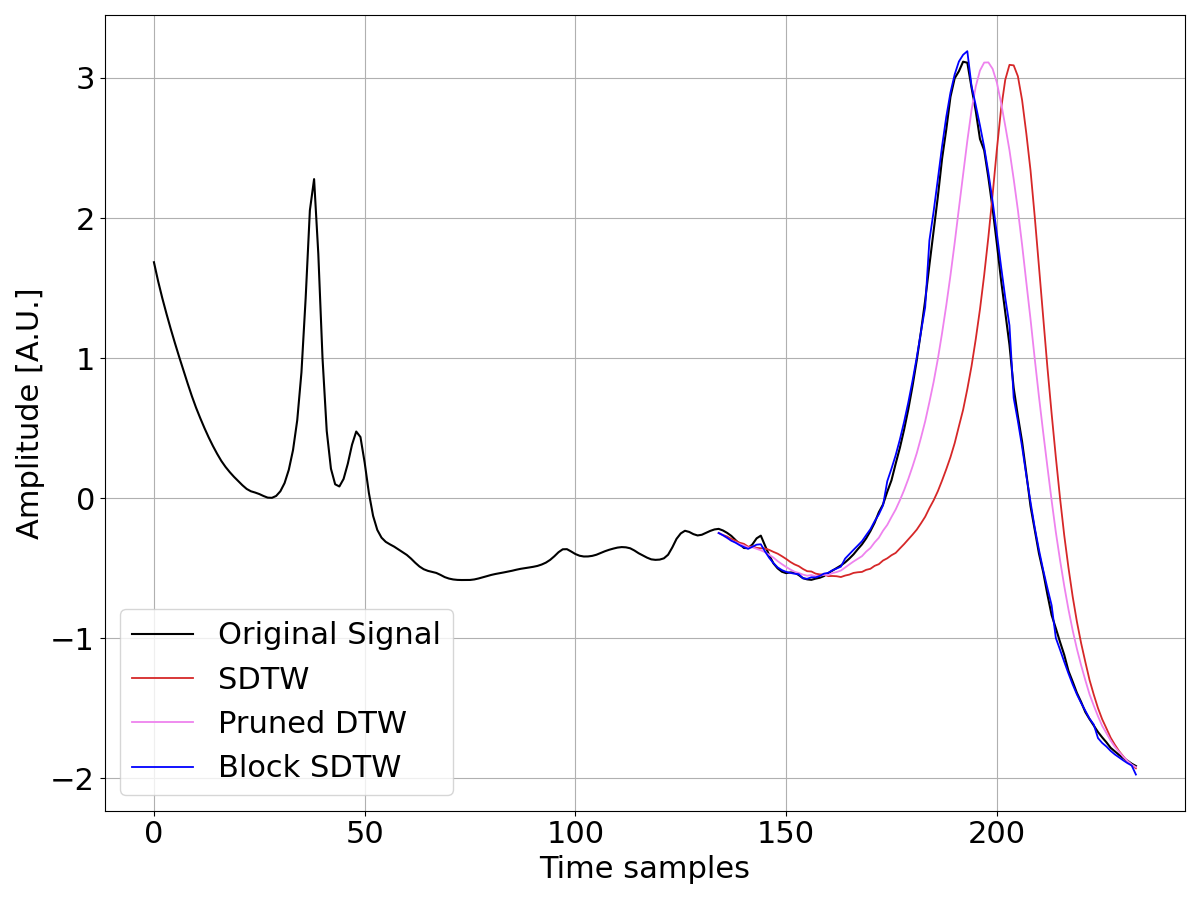}
        \caption{UCR Archive - \emph{Wine}}
    \end{subfigure}
    \begin{subfigure}[b]{0.49\textwidth}
        \includegraphics[width = \linewidth]{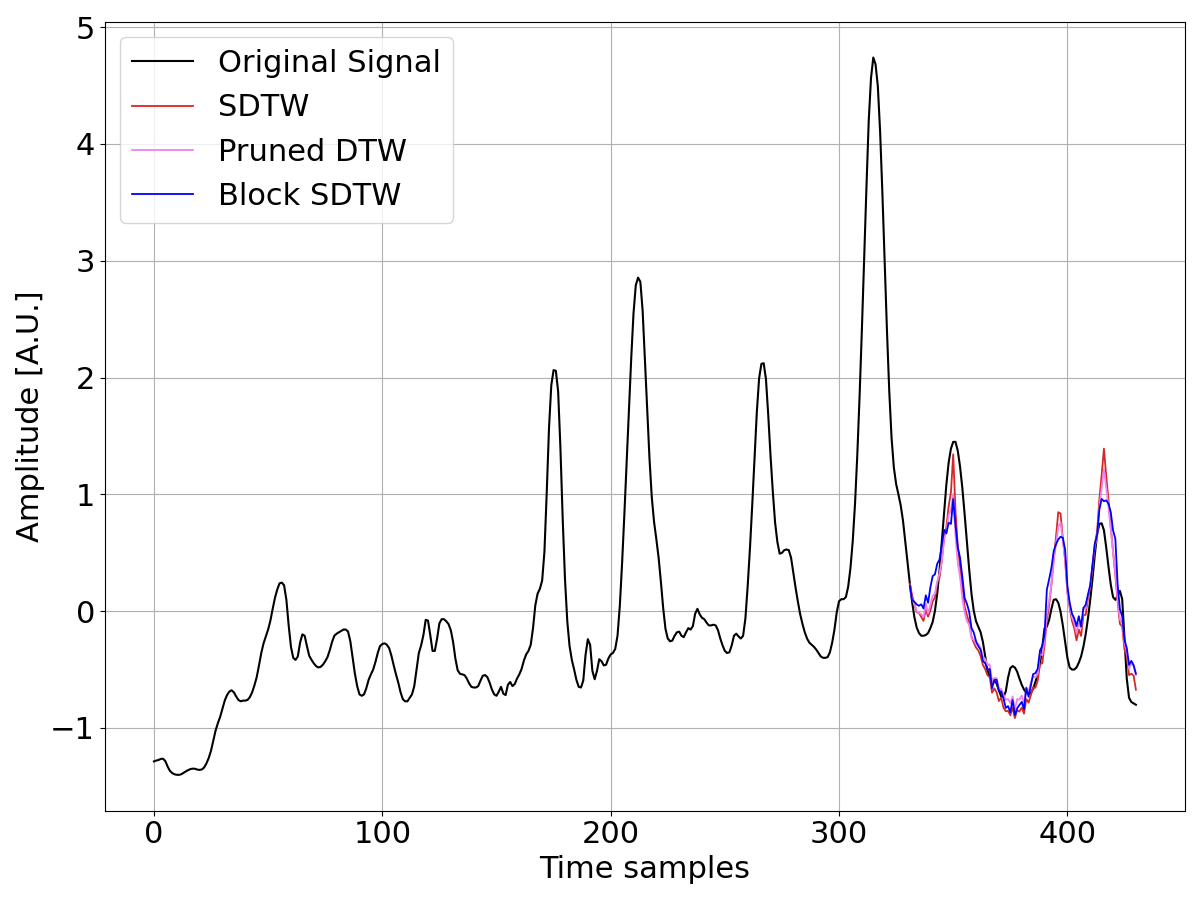}
        \caption{UCR Archive - \emph{Ham}}
    \end{subfigure}

    \caption{Case study no.2: time-series prediction based on an FFNN model: (a) \emph{Trace} dataset, (b) UCR Archive - \emph{Wafer}, (c) UCR Archive - \emph{Wine}, (d) UCR Archive - \emph{Ham}. Every subplot reports four curves: the light blue one for the original time-series to predict, the orange one for the prediction based on \gls{sdtw}, and the red one for the model trained with \gls{bdtw}.}     \label{fig:toy_example}
\end{figure*}

A few examples of predictions are reported in Fig.~\ref{fig:toy_example}. Visual inspection of Fig.~\ref{fig:toy_example} shows that prediction performance is generally satisfactory, with high variability across time-series belonging to different datasets.

\begin{figure*}
    \centering
        \includegraphics[width=\linewidth]{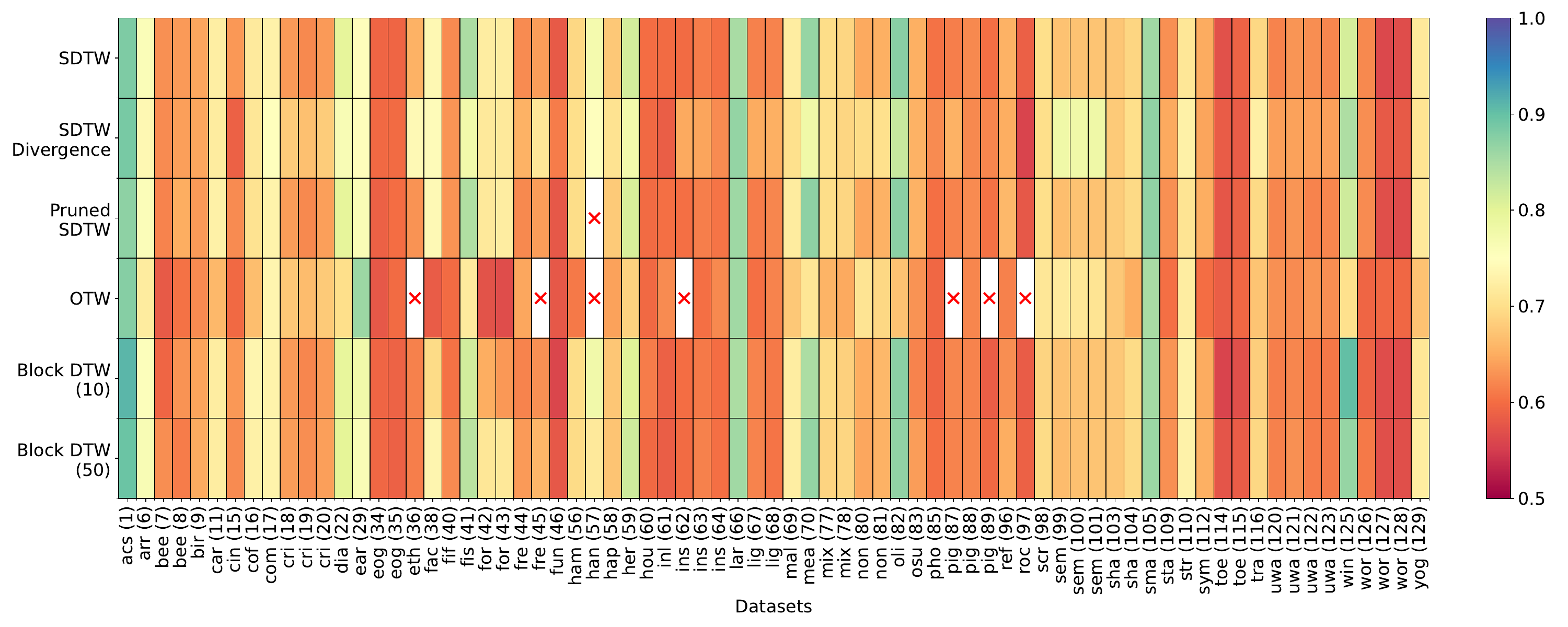}
    
    \caption{Case study no.2: Average score $E$ for all datasets in the UCR Archive with length longer than $200$ samples (test set). Each dataset is identified by the first three letters of its name (and the corresponding number of samples, see Tables~\ref{tab:details_casestudy2_2}). Red crosses indicate rare cases where training failed for a given combination of loss function and dataset.}
    \label{fig:average_score_E}
\end{figure*}

Therefore, in Fig.~\ref{fig:average_score_E}, we report the prediction efficiency score $E$ as computed for all datasets and all distance measures. Fig.~\ref{fig:average_score_E} shows the results of the test phase, where we notice a general consensus among distance measures obtained with different algorithms. 
For instance, datasets no. $34$ (namely, \emph{EOGHorizontalSignal}, abbrev. \emph{eog}) and no. $128$ (namely, \emph{Worms}, abbrev. \emph{wor}) were the most challenging to predict across all algorithmic approaches, as their corresponding $E$ values are close to $0.5$.
Based on a non-systematic visual inspection, we may guess that the large intrinsic variability of these datasets prevented the network from obtaining better predictions.
On the other hand, for datasets no.$1$ (namely, \emph{ACSF1}) and no.$82$ (namely, \emph{OliveOil}) prediction was satisfactory, with $E$ values close to its maximum value of $1$. We observed that signals in these datasets are characterized by a smaller variability, confirming the hypothesis that prediction quality is associated with the inherent variability of the input dataset. 
Finally, it is worth recalling that the neural network model used for prediction is a simple one. Further investigations using more sophisticated or deeper architectures may reveal why some datasets allowed better performance than others.


Overall, neural predictors trained with BlockDTW achieved performance comparable to those trained with the other differentiable alignment losses, while benefiting from the lower computational cost analyzed in Section~\ref{subsec:efficiency}. This indicates that the block-wise approximation does not systematically degrade the learning objective across heterogeneous time-series.

\subsection{Case Study 3: Neural Network training}

\begin{figure*}
    \centering
    \begin{subfigure}[b]{0.89\textwidth}
        \includegraphics[width=\linewidth]{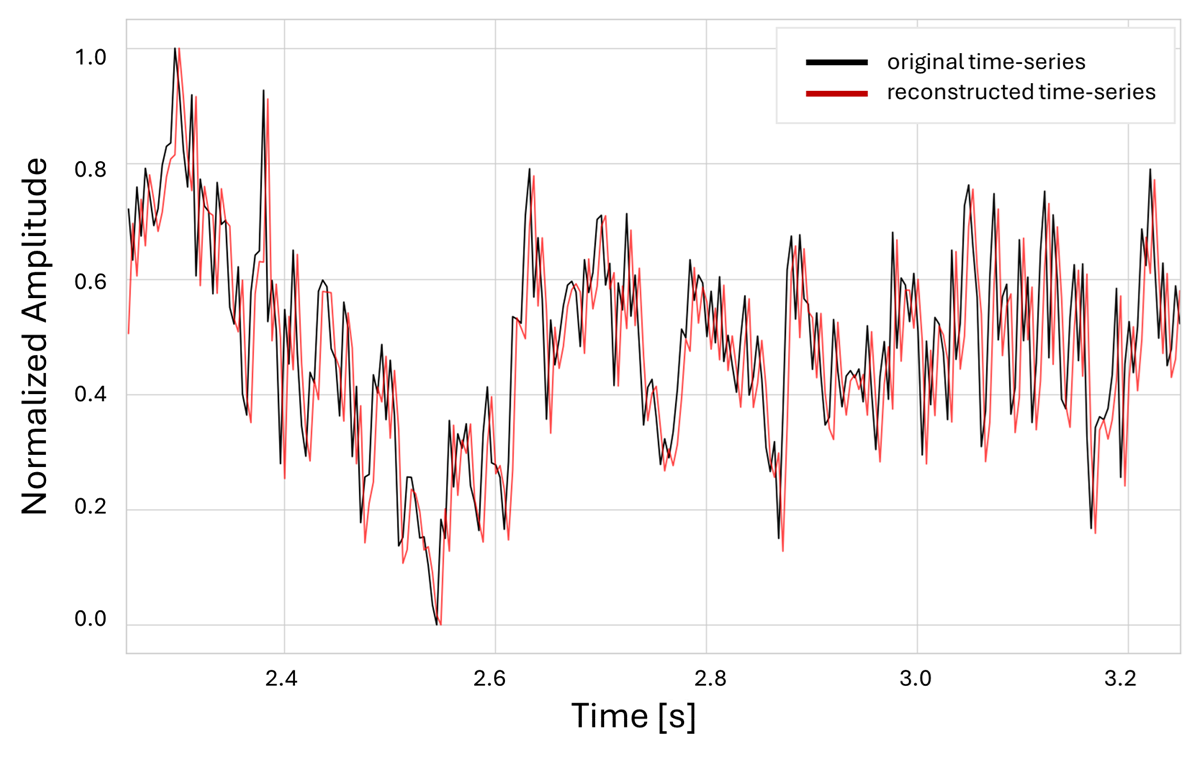}
        \caption{\gls{sdtw} loss function.}
    \end{subfigure}
    
    \begin{subfigure}[b]{0.89\textwidth}
         \includegraphics[width=\linewidth]{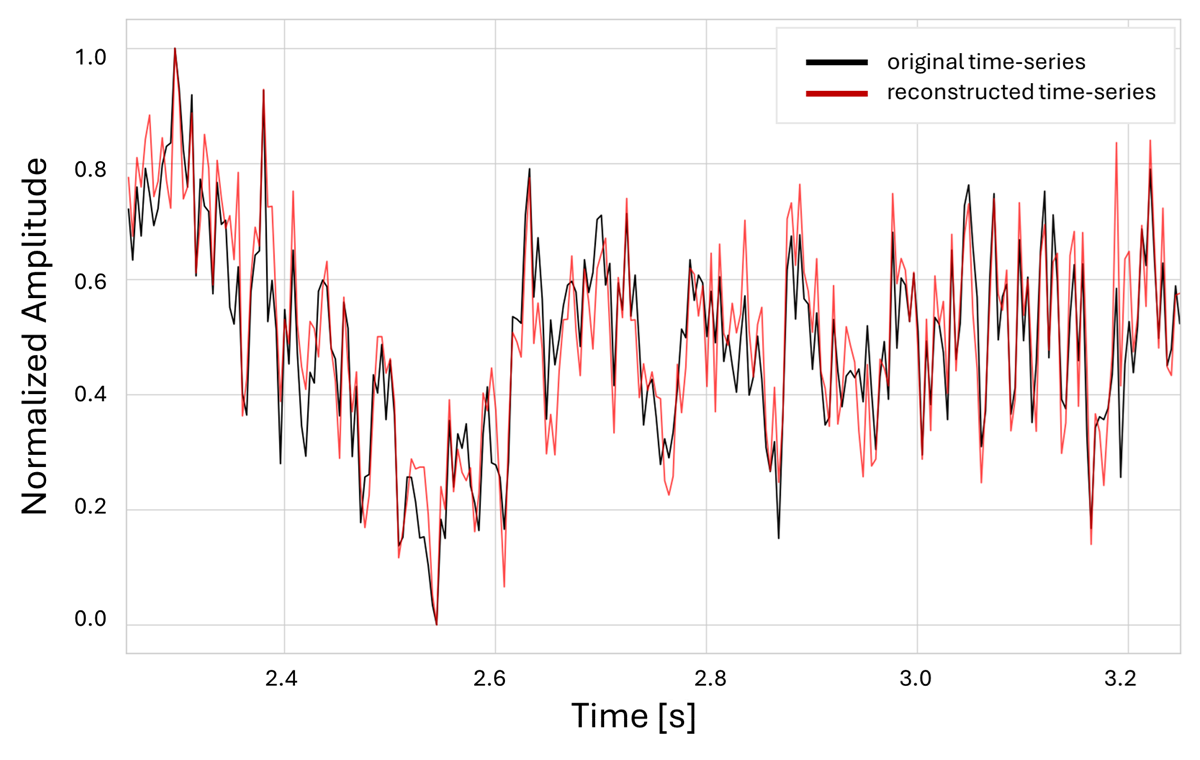}
        \caption{\gls{bdtw} loss function.}
    \end{subfigure}
    \caption{Case study no.3: High-fidelity reconstruction of multi-channel EEG time-series using the \emph{hvEEGNet} model. The model was trained with (a) \gls{sdtw} or (b) \gls{bdtw}, respectively.}
    \label{fig:hvEEGNet_reconstruction}
\end{figure*}

This case study represents the first scenario in which we needed to compute DTW efficiently. In Fig.~\ref{fig:hvEEGNet_reconstruction}, we show how \gls{bdtw} allows for a satisfactory reconstruction of noisy and complex time-series derived from multi-channel brain recordings from an EEG device. 
The \emph{\gls{bci} competition IV dataset 2a} includes EEG recordings from 9 healthy participants who were instructed to imagine different movements (e.g., right hand opening and closing). From well-established literature~\cite{pfurtscheller1999event}, the most relevant frequency range that codes such movement is $8$-$30$~Hz. Thus, $1/8 = 0.125$~s is the period of the lowest frequency component. As a rule of thumb in signal processing, a few complete periods of the component should be included in each time-series to enable decoding of the physical movement from the brain activity. Therefore, we set the \gls{bdtw}'s $b$ parameter to $125$ samples, corresponding to $0.5$~s, consistent with prior studies identifying sub-second windows as effective observation intervals for EEG analysis~\cite{yuvaraj2024optimal}.

Fig.~\ref{fig:hvEEGNet_reconstruction} shows the quality of the reconstruction of one EEG segment using \emph{hvEEGNet} trained using the \gls{bdtw} with comparison to the case in which the model was trained with \gls{sdtw}.
As expected, the output quality is lower with \gls{bdtw} than with \gls{sdtw}, but remains satisfactory and is achieved in substantially less time.

This experiment demonstrates that \gls{bdtw} can be integrated into a deep variational architecture without modifying the network or the optimization procedure. The resulting reconstructions preserve the temporal morphology of the multichannel EEG signals, indicating that the computational approximation introduced by block-wise alignment remains compatible with representation learning from complex neural data.

\subsection{Computational efficiency}
\label{subsec:efficiency}

\begin{figure*}
    \centering
    \begin{subfigure}[b]{0.49\textwidth}
        \includegraphics[width=\linewidth]{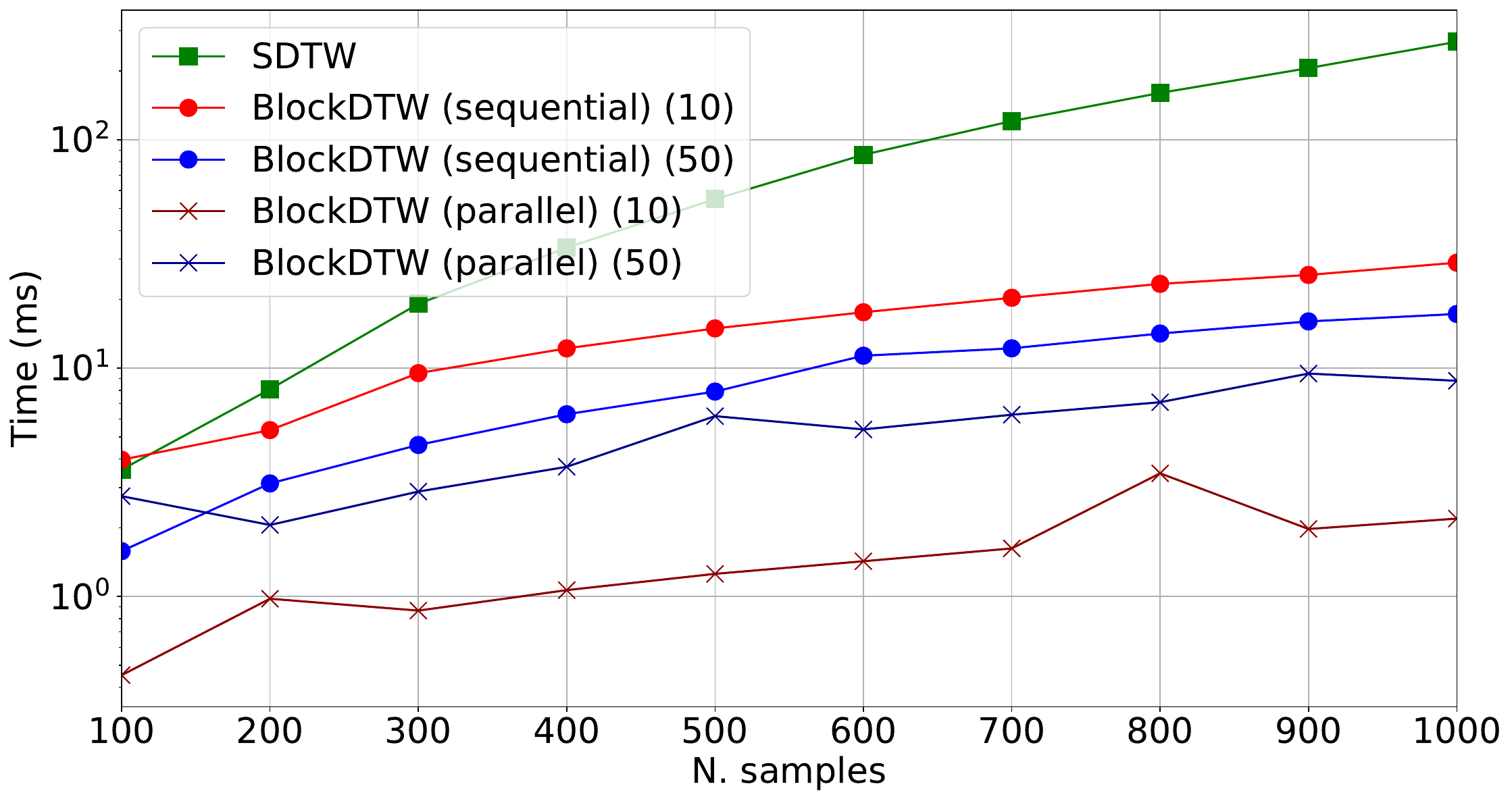}
        \caption{Colab}
    \end{subfigure}
    \begin{subfigure}[b]{0.49\textwidth}
        \includegraphics[width=\linewidth]{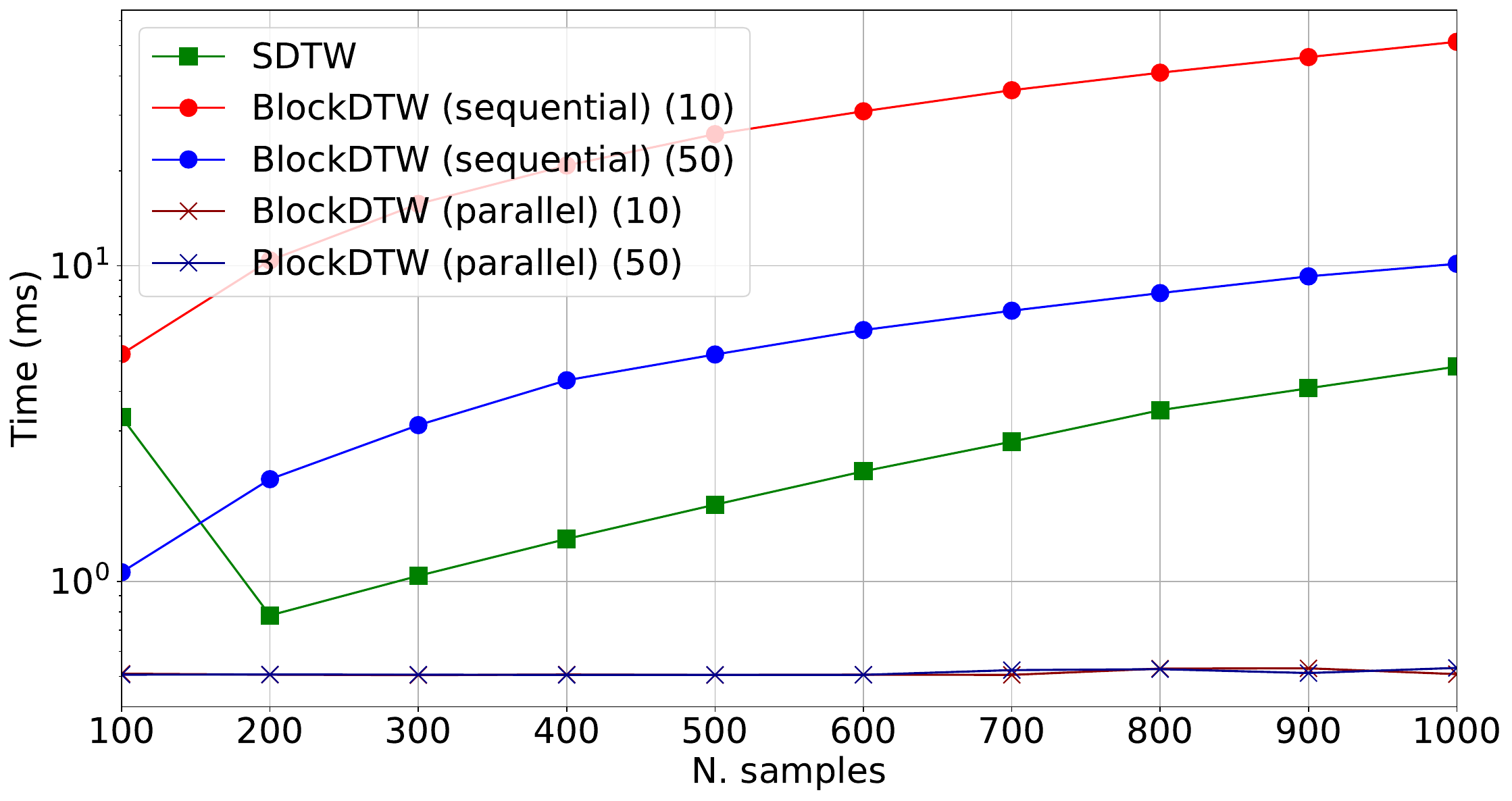}
        \caption{IRIS}
    \end{subfigure}

    \centering
    \begin{subfigure}[b]{0.5\textwidth}
        \includegraphics[width=\linewidth]{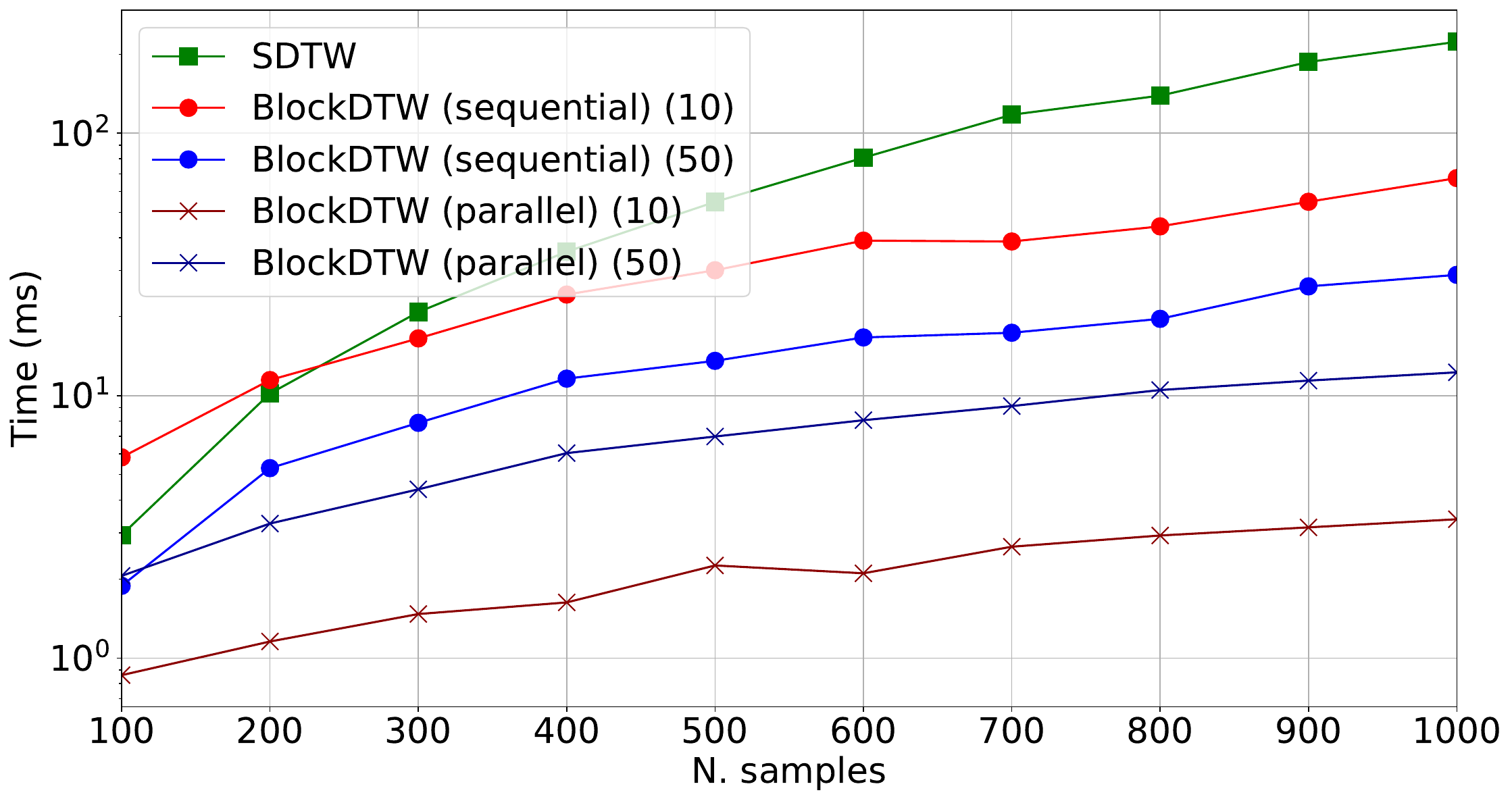}
        \caption{MacBook Pro}
    \end{subfigure}
    \caption{Comparison between the computational time required by \gls{sdtw}, sequential \gls{bdtw}, and parallel \gls{bdtw} over three different hardware configurations. Note that the y-axis is shown on a logarithmic scale and limited between \SI{0.4}{\milli\second} and \SI{250}{\milli\second}.
    }
    \label{fig:benchmark_log}
\end{figure*}

To quantify savings in terms of computational resources, we compared \gls{sdtw} and \gls{bdtw} (both with sequential and parallel implementations) with respect to the input length and the block sizes. We considered the three different hardware configurations described in Section~\ref{subsec:implem}. Fig. \ref{fig:benchmark_log} shows the results of the comparison.

We observe that \gls{sdtw} increases rapidly with the input length, as expected from its quadratic complexity. \gls{bdtw}, instead, generally achieves lower runtimes, although the actual gain depends on both the hardware architecture and the chosen block size.

In the sequential implementation, the largest improvements over \gls{sdtw} appear for long sequences and large block sizes. For instance, on the Colab hardware with sequences of length 1000, \gls{sdtw} requires approximately \SI{266}{\milli\second}, while \gls{bdtw} requires about \SI{29}{\milli\second} with $b = 10$ and \SI{19}{\milli\second} with $b = 50$, corresponding to speedups of roughly $9\times$ and $14\times$.
The only exception is the IRIS hardware (Tesla V100), where sequential \gls{bdtw} performs worse than expected. This behavior is due to the architectural characteristics of high-end GPUs. \gls{bdtw} reduces the number of arithmetic operations but introduces fine-grained dependencies between blocks: each block must wait for neighboring blocks to complete, requiring repeated kernel launches, synchronization, and non-contiguous memory accesses. On a very powerful GPU such as the V100, execution time is no longer dominated by arithmetic cost but by latency and memory coordination overhead. In contrast, \gls{sdtw} performs dense, regular computations that fully occupy the GPU cores, making it comparatively more efficient despite its higher theoretical complexity. This effect is amplified because our \gls{bdtw} implementation is built on top of the CUDA \gls{sdtw} kernel; a native CUDA implementation would likely mitigate part of this overhead. Nevertheless, on more common hardware configurations, \gls{bdtw} remains computationally preferable to \gls{sdtw}.

For the parallel \gls{bdtw} implementations, where loop-control and synchronization overhead are largely eliminated, the method consistently outperforms \gls{sdtw} across all platforms. On the MacBook Pro we observe speedups up to 66× for the longest sequences (\SI{223}{\milli\second} vs \SI{3.4}{\milli\second}) with $b = 10$. On IRIS the speedup is about $9\times$, while on Colab the improvement reaches up to $120\times$ in the most favourable case.

Although the theoretical complexity of the parallel version should depend only on the block size (i.e., \bigO{b^2}), a mild dependence on sequence length is still observed on two platforms (Colab and MacBook Pro). We attribute this to memory-management effects: the implementation relies on advanced indexing strategies to reuse the SoftDTW-CUDA kernel and evaluate all blocks simultaneously (see Appendix~\ref{apx:block_parallel_implementations}). These indexing patterns alter memory locality and introduce cache and bandwidth effects that scale weakly with the total sequence length.

Since differentiable alignment is evaluated at every optimization step, these runtime reductions can substantially lower the loss-computation overhead during neural-network training.

\section{Conclusions}
In this work, we introduced BlockDTW, a block-wise differentiable alignment loss designed to reduce the computational cost of training neural models on temporally distorted sequences.
By partitioning time-series into non-overlapping blocks and enforcing alignment constraints at block boundaries (the so-called \emph{island}), \gls{bdtw} reduces computational complexity from quadratic to linear in the time-series length, while maintaining robustness to temporal distortions and compatibility with gradient-based optimization.

We demonstrated its versatility and effectiveness in three different case studies. In time-series alignment with synthetically generated sinusoids, \gls{bdtw} closely approximated \gls{sdtw} and outperformed PruneDTW, while offering controllable sensitivity through the block size parameter. In the prediction task on the Trace dataset and a broad selection of UCR Archive datasets, neural networks trained with \gls{bdtw} achieved prediction quality comparable to state-of-the-art DTW-based losses. Finally, in a realistic healthcare scenario, \gls{bdtw} enabled efficient training of a deep neural architecture for multi-channel EEG reconstruction, yielding high-fidelity outputs with substantial reductions in computational time, up to an $8\times$ speed up compared to SoftDTW.

These results support the adoption of \gls{bdtw} as a practical and scalable learning objective for neural time-series models, particularly when differentiability, computational efficiency, and real-time feasibility are required.
%
%
Basing \gls{bdtw} on the concept of island-driven search implies that there is a similar semantic \emph{event} for both time-series, i.e., the \emph{islands}, happening roughly at the same time and with the same value. This might represent a limitation in the applicability of \gls{bdtw}. However, in the contexts we presented in this work - especially, in Section~\ref{subsec:hvEEGNet} - we can reasonably count on that assumption. For example, when two individuals perform the same cognitive or motor task, their brain signals (acquired via EEG) present very similar shapes, with the \emph{event}-related to the task eventually delayed by a few tens of milliseconds (roughly 10-100 samples, depending on the sampling frequency). Thus, \gls{bdtw} could be safely applied.
Future work will explore fully parallel GPU implementations, systematic comparisons with alternative differentiable alignment methods, online modality, and 
derivation of formal theoretical bounds.
We will also investigate overlapping block strategies to better capture long-range dependencies across block boundaries and mitigate border effects, as well as the application of \gls{bdtw} to additional tasks such as nearest-neighbor search, clustering, anomaly detection, and uncertainty-aware alignment in biomedical and industrial domains.

Finally, concurrently with the preparation of this manuscript, a novel implementation of \gls{sdtw} capable of processing sequences exceeding $1024$ samples has been released~\cite{weber2026softdtw}. Future work will involve conducting additional experiments to integrate this version into our software package and to systematically evaluate its performance relative to the currently employed implementation.

\section*{Acknowledgment}
The authors would like to thank Prof. Eamonn Keogh, Distinguished Professor in the Department of Computer Science and Engineering at the University of California, for insightful discussions on this topic.

\balance
\bibliographystyle{elsarticle-num}
\bibliography{biblio}

\newpage
\appendix
\section{Parallel \gls{bdtw} implementation }
\label{apx:block_parallel_implementations}

Consider two batches of signals, $X$ and $Y$. Each batch has size $B$ and each signal has length $n$, i.e., each batch contains $B$ signals of length $n$. The current CUDA implementation of \gls{sdtw}~\cite{maghoumi2020dissertation_softDTWCUDA_1} accepts batched inputs and directly computes the \gls{sdtw} between corresponding signal pairs from the two batches, namely
\begin{equation}
    \Delta = \textit{SDTW}(X, Y)
\end{equation}
where $\Delta$ has size $B$, with its $i$-th element storing the \gls{sdtw} value between the $i$-th signal in $X$ and the $i$-th signal in $Y$.

To implement our parallel \gls{bdtw}, we exploit this batching capability of the existing CUDA \gls{sdtw} implementation. Let $b$ denote the block size used in the computation. We reshape the batches from $[B \times n]$ to $[v \times b]$, with $v = B \cdot \frac{n}{b}$. In this way, we obtain new batches, $X_v$ and $Y_v$, of size $v$, where each element is a signal segment of length $b$. Due to the memory layout used by PyTorch, each element of these reshaped batches corresponds exactly to one of the blocks indexed by $I_k$, as defined in Algorithm~\ref{alg:sdtw_block_algorithm}. This correspondence enables us to leverage the batch-processing property of the CUDA implementation to compute the \gls{sdtw} for all blocks in parallel. A similar strategy is then applied to aggregate the loss over the blocks, restore $\Delta$ to its original shape, and compute the final \gls{bdtw} loss. An implementation in pseudocode is shown in Algorithm~\ref{alg:block_sdtw_parallel}. Note that this implementation imposes the constraint $\mod(n, b) = 0$, i.e., the signal length $n$ must be an integer multiple of the block size $b$.

\begin{algorithm}[htbp!]
	\caption[SDTW-Block algorithm]{\gls{bdtw} Algorithm}
	\label{alg:block_sdtw_parallel}
	\begin{algorithmic}
		\State $X \in \real^{B \times n}, Y \in \real^{B \times n}$  \Comment{Original batches}
        \State $v = B \cdot \frac{n}{b}$      \Comment{Compute sizes of new batches}                                      
        \State
        \State $X_v = X.\textit{reshape}(v, b)$ \Comment{Reshape $X$}
	    \State $Y_v = Y.\textit{reshape}(v, b)$  \Comment{Reshape $Y$}
        \State
        \State $\Delta_v = \textit{SDTW}(X_v, Y_v)$  \Comment{Compute SDTW for each block}
        \State
        \State $\Delta_{\textit{tmp}} = \Delta_v.\textit{reshape}(B, \frac{n}{b})$ 
        \State $\Delta_b = \Delta_{\textit{tmp}}.\textit{sum\_row()}$ \Comment{Sum along the row to get the final loss}

		\State \textrm{Return } $\Delta_b$
	\end{algorithmic}
\end{algorithm}

Note that $\Delta_v \in \mathbb{R}^{v}$ and that, upon reshaping it to a tensor of dimensions $[B, \frac{n}{b}]$, one obtains a matrix in which each row corresponds to the rows of the original batches, and each column corresponds to one of the $n/b$ blocks. Computing the sum along each row (i.e., summing all the elements in a given row) yields the final \gls{bdtw} loss.

\newpage
\begin{table}[]
    \centering
    \caption{UCR Dataset list (1)} \label{tab:details_casestudy2_1}
    \resizebox{\textwidth}{0.45\textheight}{%
        \begin{tabular}{c|c|c|c|c|}
            \cline{2-5}
                                     & Dataset Name                 & N. samples per signal & Portion of signal to predict & Reason for skipping          \\ \hline
            \multicolumn{1}{|c|}{1}  & ACSF1                 & 1460 & 6.85\%              & -                            \\
            \multicolumn{1}{|c|}{2}  & Adiac                 & 176  & 56.82\%             & Portion to predict too short \\
            \multicolumn{1}{|c|}{3}  & AllGestureWiimoteX    & 500  & 20.00\%             & -                            \\
            \multicolumn{1}{|c|}{4}  & AllGestureWiimoteY    & 500  & 20.00\%             & -                            \\
            \multicolumn{1}{|c|}{5}  & AllGestureWiimoteZ    & 500  & 20.00\%             & -                            \\
            \multicolumn{1}{|c|}{6}  & ArrowHead             & 251  & 39.84\%             & -                            \\
            \multicolumn{1}{|c|}{7}  & Beef                  & 470  & 21.28\%             & -                            \\
            \multicolumn{1}{|c|}{8}  & BeetleFly             & 512  & 19.53\%             & -                            \\
            \multicolumn{1}{|c|}{9}  & BirdChicken           & 512  & 19.53\%             & -                            \\
            \multicolumn{1}{|c|}{10} & BME                   & 128  & 78.13\%             & Portion to predict too short \\
            \multicolumn{1}{|c|}{11} & Car                   & 577  & 17.33\%             & -                            \\
            \multicolumn{1}{|c|}{12} & CBF                   & 128  & 78.13\%             & Portion to predict too short \\
            \multicolumn{1}{|c|}{13} & Chinatown             & 24   & \textgreater{}100\% & Signals too short            \\
            \multicolumn{1}{|c|}{14} & ChlorineConcentration        & 166                   & 60.24\%                      & Portion to predict too short \\
            \multicolumn{1}{|c|}{15} & CinCECGTorso          & 1639 & 6.10\%              & -                            \\
            \multicolumn{1}{|c|}{16} & Coffee                & 286  & 34.97\%             & -                            \\
            \multicolumn{1}{|c|}{17} & Computers             & 720  & 13.89\%             & -                            \\
            \multicolumn{1}{|c|}{18} & CricketX              & 300  & 33.33\%             & -                            \\
            \multicolumn{1}{|c|}{19} & CricketY              & 300  & 33.33\%             & -                            \\
            \multicolumn{1}{|c|}{20} & CricketZ              & 300  & 33.33\%             & -                            \\
            \multicolumn{1}{|c|}{21} & Crop                  & 46   & \textgreater{}100\% & Signals too short            \\
            \multicolumn{1}{|c|}{22} & DiatomSizeReduction   & 345  & 28.99\%             & -                            \\
            \multicolumn{1}{|c|}{23} & DistalPhalanxOutlineAgeGroup & 80                    & \textgreater{}100\%          & Signals too short            \\
            \multicolumn{1}{|c|}{24} & DistalPhalanxOutlineCorrect  & 80                    & \textgreater{}100\%          & Signals too short            \\
            \multicolumn{1}{|c|}{25} & DistalPhalanxTW       & 80   & \textgreater{}100\% & Signals too short            \\
            \multicolumn{1}{|c|}{26} & DodgerLoopDay         & 288  & 34.72\%             & -                            \\
            \multicolumn{1}{|c|}{27} & DodgerLoopGame        & 288  & 34.72\%             & -                            \\
            \multicolumn{1}{|c|}{28} & DodgerLoopWeekend     & 288  & 34.72\%             & -                            \\
            \multicolumn{1}{|c|}{29} & Earthquakes           & 512  & 19.53\%             & -                            \\
            \multicolumn{1}{|c|}{30} & ECG200                & 96   & \textgreater{}100\% & Signals too short            \\
            \multicolumn{1}{|c|}{31} & ECG5000               & 140  & 71.43\%             & Portion to predict too short \\
            \multicolumn{1}{|c|}{32} & ECGFiveDays           & 136  & 73.53\%             & Portion to predict too short \\
            \multicolumn{1}{|c|}{33} & ElectricDevices       & 96   & \textgreater{}100\% & Signals too short            \\
            \multicolumn{1}{|c|}{34} & EOGHorizontalSignal   & 1250 & 8.00\%              & -                            \\
            \multicolumn{1}{|c|}{35} & EOGVerticalSignal     & 1250 & 8.00\%              & -                            \\
            \multicolumn{1}{|c|}{36} & EthanolLevel          & 1751 & 5.71\%              & -                            \\
            \multicolumn{1}{|c|}{37} & FaceAll               & 131  & 76.34\%             & Portion to predict too short \\
            \multicolumn{1}{|c|}{38} & FaceFour              & 350  & 28.57\%             & -                            \\
            \multicolumn{1}{|c|}{39} & FacesUCR              & 131  & 76.34\%             & Portion to predict too short \\
            \multicolumn{1}{|c|}{40} & FiftyWords            & 270  & 37.04\%             & -                            \\
            \multicolumn{1}{|c|}{41} & Fish                  & 463  & 21.60\%             & -                            \\
            \multicolumn{1}{|c|}{42} & FordA                 & 500  & 20.00\%             & -                            \\
            \multicolumn{1}{|c|}{43} & FordB                 & 500  & 20.00\%             & -                            \\
            \multicolumn{1}{|c|}{44} & FreezerRegularTrain   & 301  & 33.22\%             & -                            \\
            \multicolumn{1}{|c|}{45} & FreezerSmallTrain     & 301  & 33.22\%             & -                            \\
            \multicolumn{1}{|c|}{46} & Fungi                 & 201  & 49.75\%             & -                            \\
            \multicolumn{1}{|c|}{47} & GestureMidAirD1       & 360  & 27.78\%             & -                            \\
            \multicolumn{1}{|c|}{48} & GestureMidAirD2       & 360  & 27.78\%             & -                            \\
            \multicolumn{1}{|c|}{49} & GestureMidAirD3       & 360  & 27.78\%             & -                            \\
            \multicolumn{1}{|c|}{50} & GesturePebbleZ1       & 455  & 21.98\%             & -                            \\
            \multicolumn{1}{|c|}{51} & GesturePebbleZ2       & 455  & 21.98\%             & -                            \\
            \multicolumn{1}{|c|}{52} & GunPoint              & 150  & 66.67\%             & Portion to predict too short \\
            \multicolumn{1}{|c|}{53} & GunPointAgeSpan       & 150  & 66.67\%             & Portion to predict too short \\
            \multicolumn{1}{|c|}{54} & GunPointMaleVersusFemale     & 150                   & 66.67\%                      & Portion to predict too short \\
            \multicolumn{1}{|c|}{55} & GunPointOldVersusYoung       & 150                   & 66.67\%                      & Portion to predict too short \\
            \multicolumn{1}{|c|}{56} & Ham                   & 431  & 23.20\%             & -                            \\
            \multicolumn{1}{|c|}{57} & HandOutlines          & 2709 & 3.69\%              & -                            \\
            \multicolumn{1}{|c|}{58} & Haptics               & 1092 & 9.16\%              & -                            \\
            \multicolumn{1}{|c|}{59} & Herring               & 512  & 19.53\%             & -                            \\
            \multicolumn{1}{|c|}{60} & HouseTwenty           & 2000 & 5.00\%              & -                            \\
            \multicolumn{1}{|c|}{61} & InlineSkate           & 1882 & 5.31\%              & -                            \\
            \multicolumn{1}{|c|}{62} & InsectEPGRegularTrain & 601  & 16.64\%             & -                            \\
            \multicolumn{1}{|c|}{63} & InsectEPGSmallTrain   & 601  & 16.64\%             & -                            \\
            \multicolumn{1}{|c|}{64} & InsectWingbeatSound   & 256  & 39.06\%             & -                            \\
            \multicolumn{1}{|c|}{65} & ItalyPowerDemand             & 24                    & \textgreater{}100\%          & Signals too short            \\ \hline
        \end{tabular}%
    }
\end{table}

\newpage
\begin{table}[]
    \centering
    \caption{UCR Dataset list (2)} \label{tab:details_casestudy2_2}
    \resizebox{\textwidth}{0.45\textheight}{%
        \begin{tabular}{c|c|c|c|c|}
            \cline{2-5}
                                      & Dataset Name               & N. samples per signal & Portion of signal to predict & Reason for skipping          \\ \hline
            \multicolumn{1}{|c|}{66}  & LargeKitchenAppliances     & 720                   & 13.89\%                      & -                            \\
            \multicolumn{1}{|c|}{67}  & Lightning2                 & 637                   & 15.70\%                      & -                            \\
            \multicolumn{1}{|c|}{68}  & Lightning7                 & 319                   & 31.35\%                      & -                            \\
            \multicolumn{1}{|c|}{69}  & Mallat                     & 1024                  & 9.77\%                       & -                            \\
            \multicolumn{1}{|c|}{70}  & Meat                       & 448                   & 22.32\%                      & -                            \\
            \multicolumn{1}{|c|}{71}  & MedicalImages              & 99                    & \textgreater{}100\%          & Signals too short            \\
            \multicolumn{1}{|c|}{72}  & MelbournePedestrian        & 24                    & \textgreater{}100\%          & Signals too short            \\
            \multicolumn{1}{|c|}{73} & MiddlePhalanxOutlineAgeGroup                        & 80 & \textgreater{}100\% & Signals too short          \\
            \multicolumn{1}{|c|}{74} & MiddlePhalanxOutlineCorrect                         & 80 & \textgreater{}100\% & Signals too short          \\
            \multicolumn{1}{|c|}{75}  & MiddlePhalanxTW            & 80                    & \textgreater{}100\%          & Signals too short            \\
            \multicolumn{1}{|c|}{76} & Missing value and variable length datasets adjusted & -  & -                   & Different folder structure \\
            \multicolumn{1}{|c|}{77}  & MixedShapesRegularTrain    & 1024                  & 9.77\%                       & -                            \\
            \multicolumn{1}{|c|}{78}  & MixedShapesSmallTrain      & 1024                  & 9.77\%                       & -                            \\
            \multicolumn{1}{|c|}{79}  & MoteStrain                 & 84                    & \textgreater{}100\%          & Signals too short            \\
            \multicolumn{1}{|c|}{80}  & NonInvasiveFetalECGThorax1 & 750                   & 13.33\%                      & -                            \\
            \multicolumn{1}{|c|}{81}  & NonInvasiveFetalECGThorax2 & 750                   & 13.33\%                      & -                            \\
            \multicolumn{1}{|c|}{82}  & OliveOil                   & 570                   & 17.54\%                      & -                            \\
            \multicolumn{1}{|c|}{83}  & OSULeaf                    & 427                   & 23.42\%                      & -                            \\
            \multicolumn{1}{|c|}{84} & PhalangesOutlinesCorrect                            & 80 & \textgreater{}100\% & Signals too short          \\
            \multicolumn{1}{|c|}{85}  & Phoneme                    & 1024                  & 9.77\%                       & -                            \\
            \multicolumn{1}{|c|}{86}  & PickupGestureWiimoteZ      & 361                   & 27.70\%                      & -                            \\
            \multicolumn{1}{|c|}{87}  & PigAirwayPressure          & 2000                  & 5.00\%                       & -                            \\
            \multicolumn{1}{|c|}{88}  & PigArtPressure             & 2000                  & 5.00\%                       & -                            \\
            \multicolumn{1}{|c|}{89}  & PigCVP                     & 2000                  & 5.00\%                       & -                            \\
            \multicolumn{1}{|c|}{90}  & PLAID                      & 1344                  & 7.44\%                       & -                            \\
            \multicolumn{1}{|c|}{91}  & Plane                      & 144                   & 69.44\%                      & Portion to predict too short \\
            \multicolumn{1}{|c|}{92}  & PowerCons                  & 144                   & 69.44\%                      & Portion to predict too short \\
            \multicolumn{1}{|c|}{93} & ProximalPhalanxOutlineAgeGroup                      & 80 & \textgreater{}100\% & Signals too short          \\
            \multicolumn{1}{|c|}{94} & ProximalPhalanxOutlineCorrect                       & 80 & \textgreater{}100\% & Signals too short          \\
            \multicolumn{1}{|c|}{95}  & ProximalPhalanxTW          & 80                    & \textgreater{}100\%          & Signals too short            \\
            \multicolumn{1}{|c|}{96}  & RefrigerationDevices       & 720                   & 13.89\%                      & -                            \\
            \multicolumn{1}{|c|}{97}  & Rock                       & 2844                  & 3.52\%                       & -                            \\
            \multicolumn{1}{|c|}{98}  & ScreenType                 & 720                   & 13.89\%                      & -                            \\
            \multicolumn{1}{|c|}{99}  & SemgHandGenderCh2          & 1500                  & 6.67\%                       & -                            \\
            \multicolumn{1}{|c|}{100} & SemgHandMovementCh2        & 1500                  & 6.67\%                       & -                            \\
            \multicolumn{1}{|c|}{101} & SemgHandSubjectCh2         & 1500                  & 6.67\%                       & -                            \\
            \multicolumn{1}{|c|}{102} & ShakeGestureWiimoteZ       & 385                   & 25.97\%                      & -                            \\
            \multicolumn{1}{|c|}{103} & ShapeletSim                & 500                   & 20.00\%                      & -                            \\
            \multicolumn{1}{|c|}{104} & ShapesAll                  & 512                   & 19.53\%                      & -                            \\
            \multicolumn{1}{|c|}{105} & SmallKitchenAppliances     & 720                   & 13.89\%                      & -                            \\
            \multicolumn{1}{|c|}{106} & SmoothSubspace             & 15                    & \textgreater{}100\%          & Signals too short            \\
            \multicolumn{1}{|c|}{107} & SonyAIBORobotSurface1      & 70                    & \textgreater{}100\%          & Signals too short            \\
            \multicolumn{1}{|c|}{108} & SonyAIBORobotSurface2      & 65                    & \textgreater{}100\%          & Signals too short            \\
            \multicolumn{1}{|c|}{109} & StarLightCurves            & 1024                  & 9.77\%                       & -                            \\
            \multicolumn{1}{|c|}{110} & Strawberry                 & 235                   & 42.55\%                      & -                            \\
            \multicolumn{1}{|c|}{111} & SwedishLeaf                & 128                   & 78.13\%                      & Portion to predict too short \\
            \multicolumn{1}{|c|}{112} & Symbols                    & 398                   & 25.13\%                      & -                            \\
            \multicolumn{1}{|c|}{113} & SyntheticControl           & 60                    & \textgreater{}100\%          & Signals too short            \\
            \multicolumn{1}{|c|}{114} & ToeSegmentation1           & 277                   & 36.10\%                      & -                            \\
            \multicolumn{1}{|c|}{115} & ToeSegmentation2           & 343                   & 29.15\%                      & -                            \\
            \multicolumn{1}{|c|}{116} & Trace                      & 275                   & 36.36\%                      & -                            \\
            \multicolumn{1}{|c|}{117} & TwoLeadECG                 & 82                    & \textgreater{}100\%          & Signals too short            \\
            \multicolumn{1}{|c|}{118} & TwoPatterns                & 128                   & 78.13\%                      & Portion to predict too short \\
            \multicolumn{1}{|c|}{119} & UMD                        & 150                   & 66.67\%                      & Portion to predict too short \\
            \multicolumn{1}{|c|}{120} & UWaveGestureLibraryAll     & 945                   & 10.58\%                      & -                            \\
            \multicolumn{1}{|c|}{121} & UWaveGestureLibraryX       & 315                   & 31.75\%                      & -                            \\
            \multicolumn{1}{|c|}{122} & UWaveGestureLibraryY       & 315                   & 31.75\%                      & -                            \\
            \multicolumn{1}{|c|}{123} & UWaveGestureLibraryZ       & 315                   & 31.75\%                      & -                            \\
            \multicolumn{1}{|c|}{124} & Wafer                      & 152                   & 65.79\%                      & Portion to predict too short \\
            \multicolumn{1}{|c|}{125} & Wine                       & 234                   & 42.74\%                      & -                            \\
            \multicolumn{1}{|c|}{126} & WordSynonyms               & 270                   & 37.04\%                      & -                            \\
            \multicolumn{1}{|c|}{127} & Worms                      & 900                   & 11.11\%                      & -                            \\
            \multicolumn{1}{|c|}{128} & WormsTwoClass              & 900                   & 11.11\%                      & -                            \\
            \multicolumn{1}{|c|}{129} & Yoga                       & 426                   & 23.47\%                      & -                            \\ \hline
        \end{tabular}%
    }
\end{table}

\end{document}